\documentclass[10pt,twocolumn,letterpaper]{article}
\usepackage[pagenumbers]{cvpr}
\usepackage[T1]{fontenc}
\usepackage{newunicodechar}
\newunicodechar{’}{\textquoteright}
\usepackage{multirow}
\usepackage{pifont}
\usepackage{fontawesome5}

\usepackage{colortbl}
\definecolor{mygray}{gray}{0.95}

\usepackage{algorithm}
\usepackage{algpseudocode}

\makeatletter
\AtBeginDocument{\def\theHALG@line{\thealgorithm.\arabic{ALG@line}}}
\makeatother

\usepackage{microtype}

\definecolor{linkblue}{rgb}{0.21,0.49,0.74}
\usepackage[pagebackref,breaklinks,colorlinks,allcolors=linkblue]{hyperref}
\hypersetup{
  pdftitle={Leaping Beyond the Teacher via Reinforced On-Policy Distillation for Robotic Manipulation},
  pdfauthor={Zhonghao Yan, Hao Chen, Nuowei Han, Di Wu, Xuheng Zhang, Odin Zhang, Peng Jia, Pheng-Ann Heng}
}

\title{Leaping Beyond the Teacher via Reinforced On-Policy Distillation \\ for Robotic Manipulation}
\author{
Zhonghao Yan\textsuperscript{1,*}\quad
Hao Chen\textsuperscript{1,*,\textdagger}\quad
Nuowei Han\textsuperscript{2,*}\quad
Di Wu\textsuperscript{4,*}\\[0.35em]
Xuheng Zhang\textsuperscript{2}\quad
Odin Zhang\textsuperscript{1}\quad
Peng Jia\textsuperscript{3}\quad
Pheng-Ann Heng\textsuperscript{1,\faEnvelope}\\[0.5em]
{\normalsize \textsuperscript{1}The Chinese University of Hong Kong\quad
\textsuperscript{2}Peking University}\\
{\normalsize \textsuperscript{3}Simplexity Robotics\quad
\textsuperscript{4}Tongji University}\\[0.35em]
{\small \textsuperscript{*}Equal contribution\quad
\textsuperscript{\textdagger}Project lead\quad
\textsuperscript{\faEnvelope}Corresponding author}
}

\begin{document}

\twocolumn[{%
\renewcommand\twocolumn[1][]{#1}%
\maketitle
\begin{center}
    \centering
    \vspace{-4mm}
    \includegraphics[width=1\textwidth]{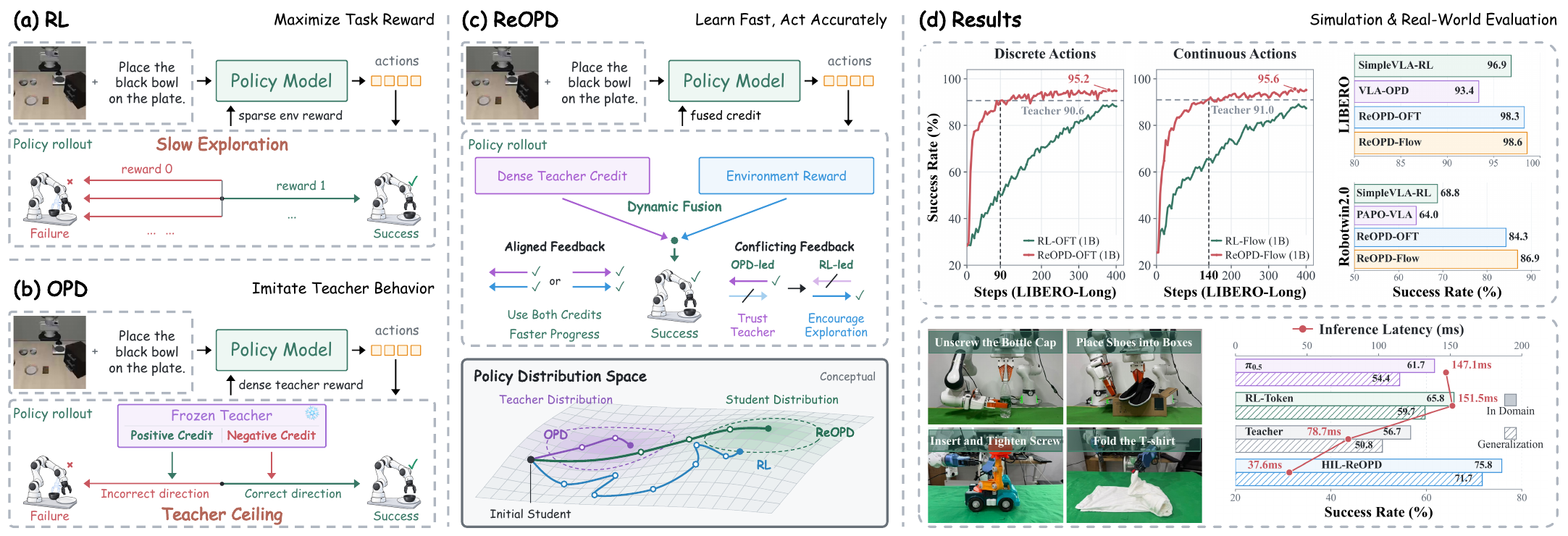}
    \vspace{-6mm}
    \captionof{figure}{
        \textbf{The Overview of ReOPD.} Unlike (a) RL that explores slowly under sparse rewards and (b) OPD that remains bounded by its teacher, (c) ReOPD dynamically fuses dense teacher credits with environmental feedback through a stage-adaptive leader-follower mechanism, achieving (d) rapid training convergence while surpassing the teacher in both task performance and inference speed.}
    \label{fig:teaser}
    \vspace{1mm}
\end{center}%
}]

\begin{abstract}
In vision-language-action (VLA) post-training, reinforcement learning (RL) with sparse rewards can penalize valid intermediate actions in failed trajectories, slowing early convergence. On-policy distillation (OPD) provides dense teacher guidance but does not directly optimize task success and can constrain later improvements.
We propose Reinforced On-Policy Distillation (ReOPD), which dynamically shifts priority from teacher guidance to environmental feedback and retains secondary credits only when they favor the same policy update direction as the leading signal.
This supports rapid initial learning by the student policy and continued exploration to surpass the teacher.
ReOPD supports both parallel discrete and flow-matching continuous action generation, instantiated as ReOPD-OFT and ReOPD-Flow.
We further introduce HIL-ReOPD, which incorporates human-corrected trajectory segments alongside autonomous rollouts for efficient real-world robot learning.
On LIBERO and RoboTwin 2.0 benchmarks, both instantiations converge rapidly and outperform RL-only training, with the resulting 1B student policies ultimately surpassing their corresponding 4B teachers in task performance.
Across four real-world tasks on two robot embodiments, HIL-ReOPD improves task success and generalization over supervised fine-tuning and RL baselines, while the trained student policies achieve a $2.1\times$ inference speedup over their teachers.
{\normalfont\small Project page: \url{https://zzzyzh.github.io/reopd.github.io/}.}
\end{abstract}

\vspace{-4mm}
\section{Introduction}

Vision-Language-Action (VLA) models have recently demonstrated remarkable capabilities across diverse robotic manipulation tasks~\cite{intelligence2025pi_,black2024pi_0,liu2025hybridvla,chen2025fast,kim2025fine}. By adapting pretrained vision-language backbones~\cite{beyer2024paligemma,bai2025qwen3vltechnicalreport,touvron2023llama,karamcheti2024prismatic} for action prediction, they bring broad perceptual and semantic knowledge to robot control. Translating these capabilities into practical deployment, however, requires both reliable task execution and efficient inference. Policies trained through offline supervised fine-tuning (SFT) can accumulate errors when their actions lead to states outside the demonstration distribution~\cite{liu2025can,li2025simplevla}. Meanwhile, large backbones incur substantial computational cost and inference latency, limiting their use in real-time robotic control~\cite{wen2025tinyvla,yang2026efficientvla}. These limitations motivate a post-training approach that improves task performance through interaction while transferring the capabilities of a large model to a compact policy.

Online reinforcement learning (RL) enables VLA policies to improve through environmental interaction~\cite{lu2025vla,liu2025can,chen2025pirl,zang2025rlinf,chen2026last,li2025simplevla,chen2025conrft,luo2024serl}. In sparse-reward manipulation, however, outcomes provide little feedback on intermediate actions, which makes credit assignment difficult and slows learning (Figure~\ref{fig:teaser}(a)). On-policy distillation (OPD)~\cite{agarwal2024policy}, studied in language and vision-language model post-training~\cite{song2026survey,li2026rethinking,xu2026tip,li2026video}, offers a complementary source of supervision. A teacher scores outputs sampled by the current student, providing dense feedback on the student's own trajectories. This feedback can accelerate learning and transfer a larger model's capabilities to a smaller student. Yet teacher agreement alone does not directly optimize task completion. Without environmental feedback, OPD provides no explicit mechanism to resolve conflicts between the teacher's preferences and the actions that lead to physical success (Figure \ref{fig:teaser} (b)).

To address these complementary limitations, we propose \textbf{Reinforced On-Policy Distillation (ReOPD)}, a post-training framework for VLA models that resolves conflicts between teacher guidance and environmental feedback through a stage-adaptive \textit{leader-follower} mechanism, as shown in Figure \ref{fig:teaser} (c). During policy optimization, the leading signal determines whether to increase or decrease the likelihood of sampled action tokens, while the other signal contributes only when it supports the same update direction. Early in training, teacher guidance takes the lead to accelerate the acquisition of useful behaviors, with conflicting environmental feedback filtered out to protect promising intermediate actions in failed rollouts. As training progresses and the student achieves higher task success, a predefined schedule shifts leadership to environmental feedback. The student then relies primarily on RL and continued exploration through environmental interaction to improve performance, while conflicting teacher guidance is suppressed.

To demonstrate the generality of ReOPD, we instantiate its training objective in two widely used policy formulations: (1) parallel discrete action prediction~\cite{kim2025fine}, termed \textbf{ReOPD-OFT}, and (2) continuous action generation via flow matching~\cite{black2024pi_0}, termed \textbf{ReOPD-Flow}. Both variants use a 4B teacher model and a 1B student policy, with both backbones initialized from pretrained Qwen3-VL weights~\cite{bai2025qwen3vltechnicalreport}. 
For real-world robot learning, we further develop a human-in-the-loop (HIL) extension of ReOPD-OFT. Specifically, we map human corrective actions to valid tokens in the student's categorical action space, allowing their likelihoods to be evaluated directly under the student policy. 
These human-corrected trajectory segments are then incorporated into policy updates alongside autonomous rollouts, helping the student acquire effective behaviors when its own success rate is low and thereby accelerating early convergence.

We evaluate ReOPD-OFT and ReOPD-Flow on two simulation benchmarks, LIBERO~\cite{liu2023libero} and RoboTwin 2.0~\cite{chen2025robotwin}.
Across both instantiations, ReOPD enables rapid convergence and yields higher task success rates than RL-only training, as shown in Figure \ref{fig:teaser} (d).
The resulting 1B student policies ultimately surpass their 4B teachers trained with SFT in performance.
We further evaluate HIL-ReOPD on four real-world manipulation tasks across two robot embodiments.
HIL-ReOPD outperforms SFT and RL baselines in task success and generalizes better to unseen objects, backgrounds, and lighting conditions.
On real robots, the trained student policies also achieve a $2.1\times$ inference speedup over their 4B teachers.
Our main contributions are as follows: 

\begin{itemize}
    \item We propose \textbf{ReOPD}, a post-training framework featuring a stage-adaptive \emph{leader-follower} mechanism for VLA models. ReOPD dynamically balances teacher guidance and environmental feedback, enabling rapid early learning and sustained policy improvement.
    \item We instantiate ReOPD in both parallel discrete and flow-matching continuous policies, and further introduce HIL-ReOPD, which integrates human corrections to enable efficient real-world robot learning.
    \item We validate ReOPD on LIBERO and RoboTwin 2.0 and HIL-ReOPD on four real-world tasks across two embodiments, demonstrating improvements in learning efficiency, task success, and generalization over baselines.
\end{itemize}

\section{Related Work}

\subsection{Reinforcement Learning for VLA Models}

Reinforcement learning (RL) enables policies to improve beyond imitation by learning through environmental interaction~\cite{sutton2018rl}.
Recent online RL frameworks train VLA policies through parallel interaction with simulated environments, improving task performance and generalization~\cite{liu2025can,li2025simplevla,chen2025pirl,chen2025tgrpofinetuningvisionlanguageactionmodel,zang2025rlinf,chen2026last,zhang2025reinflow}.
For example, SimpleVLA-RL~\cite{li2025simplevla} supports discrete action prediction, while $\pi_{RL}$~\cite{chen2025pirl} supports continuous action generation.
Further efforts extend RL to real-world robots, where costly resets and hardware constraints make sample-efficient learning essential~\cite{luo2025precise,chen2025conrft,xu2026rltoken,xiao2025pld,lei2025rl}.
For example, HIL-SERL~\cite{luo2025precise} learns dexterous skills from demonstrations and human corrections, while RL Token~\cite{xu2026rltoken} trains a lightweight actor-critic on VLA features.
However, sparse rewards can hinder credit assignment and slow convergence in these methods.

\subsection{On-Policy Distillation}

On-policy distillation (OPD) \cite{agarwal2024policy} has emerged as an effective post-training paradigm for large language models and vision language models \cite{gu2023minillm,gu2024minillm,xu2026tip,wu2026policy,song2026survey,li2026rethinking,li2026video,yuan2026vision}, providing dense token-level supervision by evaluating teacher distributions on student-generated trajectories. 
Recent studies~\cite{oh2026kl,jang2026stable,agarwal2024policy,gu2023minillm} further improve its efficiency and robustness through sampled-token estimation and strategies for handling teacher--student distribution mismatch.
OPD has also been extended to robotic manipulation. VLA-OPD~\cite{zhong2026vlaopd} applies distillation to transfer knowledge from an RL-trained teacher to a student.
RPD~\cite{julg2025rpd} combines PPO with imitation of teacher-generated actions without explicitly resolving conflicts between teacher guidance and environmental feedback.
ReOPD uses teacher likelihoods to score student-sampled actions and fuses these credits with environmental feedback through stage-adaptive leadership and conflict filtering.

\section{Methodology}

\subsection{Preliminaries}

\noindent\textbf{VLA Formulation.}
We formulate the Vision-Language-Action (VLA) model as a policy $\pi_\theta$ that maps multimodal observations $\mathbf{s}_t$ (visual inputs and language instructions) to a chunk $\mathbf{a}_t$ of $H$ actions, where $t$ indexes chunk-level decisions.
Each single-step action is a $d_a$-DoF control vector, where $d_a = 7$ for single-arm robots (3-DoF translation, 3-DoF rotation, and 1-DoF gripper) and $d_a = 14$ for dual-arm systems via vector concatenation.
Existing VLAs typically parameterize policy actions through either a continuous flow-matching head \cite{black2024pi_0} or a parallel discrete token predictor \cite{kim2025fine}. 
In this work, we demonstrate that our proposed method is adaptable to both of these paradigms.

\noindent\textbf{RL for VLA Formulation.}
Reinforcement Learning (RL) optimizes $\pi_\theta$ through closed-loop interaction over trajectories $\tau$ containing $T+1$ decisions. At step $t$, the model observes $\mathbf{s}_t$, executes a sampled chunk $\mathbf{a}_t \sim \pi_\theta(\cdot \mid \mathbf{s}_t)$, and transitions to $\mathbf{s}_{t+1}$. In our setting, the environment provides only a sparse trajectory-level reward $r_T$ upon episode completion, with $r_t=0$ for $t<T$. The objective is to maximize the expected discounted return:
\begin{equation}
    \mathcal{J}_{\mathrm{RL}}(\theta) = \mathbb{E}_{\tau \sim \pi_\theta} \left[ \gamma^T r_T \right],
\end{equation}
where $\gamma\in[0,1]$ is the discount factor.

\noindent\textbf{OPD for VLA Formulation.}
Originating from the realm of large language models (LLMs), On-Policy Distillation (OPD)~\cite{agarwal2024policy} provides dense supervision on student-generated rollouts $\tau \sim \pi_\theta$. At decision step $t$ and token position $j$, OPD queries a fixed teacher policy $\pi_{\mathrm{tea}}$ to obtain the target distribution $q_j(\cdot \mid \mathbf{s}_t)$. We maximize the negative token-level reverse KL divergence between the student distribution $p_{\theta,j}$ and the teacher $q_j$:
\begin{equation}
    \mathcal{J}_{\mathrm{OPD}}(\theta) = -\mathbb{E}_{t,j} \left[ \mathcal{D}_{\mathrm{KL}}\left( p_{\theta,j}(\cdot \mid \mathbf{s}_t) \parallel q_j(\cdot \mid \mathbf{s}_t) \right) \right],
\end{equation}
where $\mathbb{E}_{t,j}$ averages over all action tokens.

\begin{figure*}[t] 
    \centering
    \includegraphics[width=\textwidth]{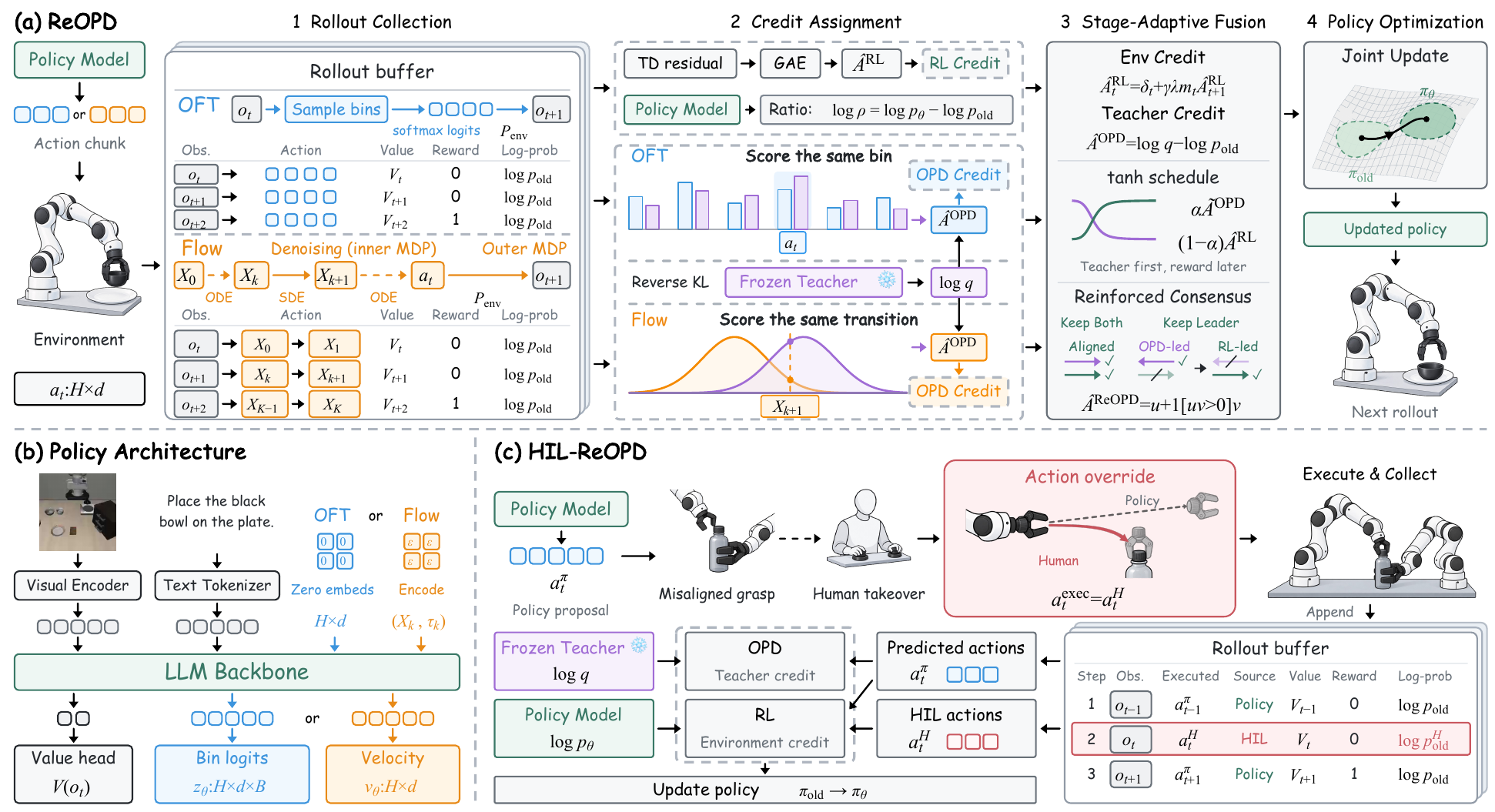} 
    \vspace{-6mm}
    \caption{\textbf{The Framework of ReOPD.} (a) During post-training, the student policy collects action bins or flow transitions from closed-loop rollouts and is updated with teacher credits and environmental feedback fused by a stage-adaptive leader-follower mechanism. (b) The shared policy architecture, where visual and text tokens are processed by an LLM backbone to predict either action bin logits or continuous velocities, equipped with a value head to estimate state values for RL advantage computation. (c) Real-world execution with Human-in-the-Loop (HIL) integration, where quantized human takeovers and policy-explored rollouts are co-buffered to perform joint policy updates.}
    \label{fig:method}
    \vspace{-1mm}
\end{figure*}

\subsection{Reinforced On-Policy Distillation}
\label{sec:reopd}
Environmental advantages provide outcome-grounded feedback but can penalize useful intermediate actions in unsuccessful rollouts, whereas teacher credits offer dense guidance but can constrain improvements beyond the teacher.
To overcome these limitations, we introduce ReOPD, a stage-adaptive \textit{leader-follower} mechanism to integrate both signals, as shown in Figure \ref{fig:method} (a). By dynamically shifting the optimization priority from the teacher to the environment, ReOPD filters out conflicting secondary credits at each iteration. This enables the policy to bootstrap rapidly from teacher priors and ultimately surpass the teacher through outcome-driven exploration.
We optimize the policy over $N$ iterations, with each iteration alternating between two primary phases: rollout collection and policy optimization.

\noindent\textbf{Rollout Collection.}
At each training iteration $n$, the student policy $\pi_{\theta_{\mathrm{old}}}$ interacts with the environment to generate trajectories, where $\theta_{\mathrm{old}}$ is a frozen snapshot of the student parameters at the start of the iteration.
At decision step $t$, it executes an $H$-step action chunk $\mathbf{a}_t$ conditioned on $\mathbf{s}_t$; the environment provides a sparse task reward only upon episode completion.
Each action chunk is represented by $J$ action-token positions, with $p_{\theta_{\mathrm{old}},j}$ denoting the rollout student's conditional distribution at position $j$.
ReOPD assigns two credits to each action token.
First, the chunk-level environmental advantage $\hat{A}_t^{\mathrm{RL}}$ is computed from environmental rewards and rollout value estimates using GAE \cite{schulman2015high}, standardized over the rollout batch, and shared across all $J$ positions.
Second, the fixed teacher scores the sampled output at each position $j$ using its conditional distribution $q_j$.
The teacher and rollout-student likelihoods of the same sampled output under identical conditioning determine the token-level distillation credit $\hat{A}_{t,j}^{\mathrm{OPD}}$.
To make the two credits comparable in scale, we normalize $\hat{A}_{t,j}^{\mathrm{OPD}}$ by its uncentered batch root mean square $r_n$, yielding $\tilde{A}_{t,j}^{\mathrm{OPD}}=\hat{A}_{t,j}^{\mathrm{OPD}}/r_n$.

\noindent\textbf{Stage-Adaptive Reinforced Consensus.}
ReOPD uses a fusion coefficient $\alpha_n\in[0,1]$ to assign complementary weights $\alpha_n$ and $1-\alpha_n$ to the teacher credit and environmental advantage, respectively.
The signal with the larger weight serves as the leader, with ties assigned to the environment.
Leadership therefore switches at the intersection of the two weights, where $\alpha_n=1-\alpha_n=1/2$.
The follower contributes when it agrees in sign with the leader.
Denoting the weighted leader and follower credits by $u_{t,j}$ and $v_{t,j}$, respectively, we define
\begin{equation}
\begin{gathered}
(u_{t,j},v_{t,j})=
\begin{cases}
\big(\alpha_n\tilde{A}_{t,j}^{\mathrm{OPD}},\,
(1-\alpha_n)\hat{A}_t^{\mathrm{RL}}\big),
& \alpha_n>\tfrac{1}{2},\\[2pt]
\big((1-\alpha_n)\hat{A}_t^{\mathrm{RL}},\,
\alpha_n\tilde{A}_{t,j}^{\mathrm{OPD}}\big),
& \alpha_n\le\tfrac{1}{2},
\end{cases}\\[3pt]
\hat{A}_{t,j}^{\mathrm{ReOPD}}
=u_{t,j}+\mathbf{1}[u_{t,j}v_{t,j}>0]\,v_{t,j}.
\end{gathered}
\label{eq:fusion}
\end{equation}
The fused advantage preserves the leader's sign, while the follower can only reinforce its update direction.
When the teacher leads, conflicting environmental advantages are filtered out to protect useful intermediate actions from noisy trajectory-level penalties.
Once the environment leads, conflicting teacher credits are suppressed so that grounded task feedback can guide improvements beyond the teacher.

To shift the priority from the teacher to the environment, we decrease $\alpha_n$ from $1$ to $0$ using a normalized tanh schedule over $n=0,\ldots,N-1$.
Specifically, we define $\omega_n=\frac{(1-\phi)n}{\phi(N-1)+(1-2\phi)n}$ and compute $\alpha_n$ as
\begin{equation}
\alpha_n=\frac{1}{2}
\left[1-\frac{\tanh\!\big(\kappa(\omega_n-\tfrac{1}{2})\big)}
{\tanh(\kappa/2)}\right].
\label{eq:schedule}
\end{equation}
The schedule has two hyperparameters: $\kappa>0$ controls the transition sharpness, while $\phi\in(0,1)$ determines when the two weights intersect and leadership passes from the teacher to the environment.
Specifically, $\alpha_0=1$, $\alpha_{N-1}=0$, and the continuous schedule satisfies $\alpha_n=1-\alpha_n=1/2$ at normalized training progress $n/(N-1)=\phi$.
We use $\kappa=6$ and $\phi=1/4$, providing an initial period of teacher-led bootstrapping and reserving approximately three quarters of training for environment-led exploration.
Due to space limitations, further motivation, comparison and analysis of this schedule are provided in Appendix~\ref{sec:additional_quantitative_analysis}.

\noindent\textbf{Policy Optimization.}
To optimize the student policy, we retain the fused advantage $\hat{A}_{t,j}^{\mathrm{ReOPD}}$ at each action token position.
During optimization, $p_{\theta,j}$ denotes the conditional distribution at position $j$ under the student policy being updated, while $p_{\theta_{\mathrm{old}},j}$ remains fixed.
For each decision $t$, $\rho_t(\theta)$ is the ratio of the current student's joint likelihood to the frozen rollout student's joint likelihood, evaluated on the same stored sample under identical conditioning across all $J$ action-token positions.
To apply each fused advantage to its own position under this joint ratio, we write $\rho_t^{(j)}(\theta)=\rho_{t,j}(\theta)\operatorname{sg}[\rho_t(\theta)/\rho_{t,j}(\theta)]$, where $\rho_{t,j}(\theta)$ is the ratio at position $j$ and $\operatorname{sg}[\cdot]$ stops the gradient.
Thus $\rho_t^{(j)}$ equals $\rho_t$ in value at every position but passes the gradient only through position $j$.
To stabilize updates on the collected rollouts, we maximize a clipped importance-weighted objective~\cite{schulman2017proximal} that sums one clipped term over all $J$ positions:
\begin{equation}
\begin{aligned}
\mathcal{J}_{\mathrm{ReOPD}}(\theta)
&=\hat{\mathbb{E}}_t\!\left[
\sum_{j=1}^{J}\ell_{\mathrm{policy}}\!\left(
\rho_t^{(j)}(\theta),\hat{A}_{t,j}^{\mathrm{ReOPD}}
\right)\right],\\
\ell_{\mathrm{policy}}(\rho,A)
&=\min\!\left\{\rho A,\,
\operatorname{clip}(\rho,1-\epsilon_-,1+\epsilon_+)A\right\},
\end{aligned}
\label{eq:reopd_objective}
\end{equation}
where $\hat{\mathbb{E}}_t$ averages over chunk-level decisions in the rollout batch.
We use asymmetric clipping with $\epsilon_-=0.2$ and $\epsilon_+=0.28$ by default.
Each position contributes one objective term, with clipping applied using the joint likelihood ratio of its chunk and its own fused advantage.
The stored samples, conditioning inputs, rollout-policy likelihoods, and fused advantages remain fixed during policy optimization.
Similar to prior methods~\cite{li2025simplevla,chen2026last,chen2025pirl}, we attach an MLP-based value head to the backbone output of the final prompt token and train it to regress environmental returns.
Its predictions provide the state values used to compute $\hat{A}_t^{\mathrm{RL}}$ via GAE.

\subsection{Instantiations of ReOPD}
\label{sec:instantiation}

To demonstrate the generality of ReOPD, we instantiate it with two widely used policy paradigms: (1) parallel discrete and (2) flow-matching continuous action generation.
Both instantiations compute the environmental advantage $\hat{A}_t^{\mathrm{RL}}$ using the GAE procedure.
Each instantiation specifies the conditional distributions used to compute $\hat{A}_{t,j}^{\mathrm{OPD}}$ and $\rho_t(\theta)$ for the procedure in \cref{sec:reopd}.
As shown in Figure \ref{fig:method} (b), both adopt a Qwen3-VL-based architecture~\cite{bai2025qwen3vltechnicalreport} comprising a visual encoder \cite{tschannen2025siglip} and an LLM backbone.
We pair a 4B teacher with a 1B student constructed by retaining only the first quarter of the teacher's LLM backbone layers.
The value head introduced in \cref{sec:reopd} is implemented with a four-layer MLP applied to the hidden state of the final prompt token \cite{li2025simplevla,chen2026last,chen2025pirl}.
More model details and step-by-step implementation descriptions are provided in the Appendices~\ref{sec:policy_model_details} and~\ref{sec:instantiation_details_of_reopd}.

\noindent\textbf{Parallel Discrete Actions.}
Following parallel action decoding~\cite{kim2025fine}, we propose \textbf{ReOPD-OFT}, which normalizes each action coordinate and discretizes it into one of $B$ bins, each represented by a dedicated vocabulary token.
We append $J=H \times d_a$ zero-embedded action placeholders to the multimodal prompt and decode all tokens in a single forward pass, with bidirectional attention among the placeholders.
During rollout, the student samples $a_{t,j}$ from the categorical distribution $p_{\theta_{\mathrm{old}},j}$ at each position and maps the resulting tokens back to continuous controls for execution.
To compute the OPD credits and policy ratios, we evaluate the probabilities of these tokens under the current student and fixed teacher:
\begin{equation}
\begin{aligned}
p_{\theta,j}(a_{t,j}\mid\mathbf{s}_t)
&=\operatorname{softmax}\!\big(\mathbf{z}_{\theta,j}(\mathbf{s}_t)\big)_{a_{t,j}},\\
q_j(a_{t,j}\mid\mathbf{s}_t)
&=\operatorname{softmax}\!\big(\mathbf{z}_{\mathrm{tea},j}(\mathbf{s}_t)\big)_{a_{t,j}},
\end{aligned}
\label{eq:oft}
\end{equation}
where $\mathbf{z}_{\theta,j},\mathbf{z}_{\mathrm{tea},j}\in\mathbb{R}^{B}$ are the corresponding logits.
The rollout probability $p_{\theta_{\mathrm{old}},j}$ is computed in the same way using the student snapshot frozen at the start of each training iteration.
These probabilities then yield the token-level OPD credit and chunk-level policy ratio:
\begin{equation}
\begin{aligned}
\hat{A}_{t,j}^{\mathrm{OPD}}
&=\log q_j(a_{t,j}\mid\mathbf{s}_t)
-\log p_{\theta_{\mathrm{old}},j}(a_{t,j}\mid\mathbf{s}_t),\\
\rho_t(\theta)
&=\frac{\pi_\theta(\mathbf{a}_t\mid\mathbf{s}_t)}
{\pi_{\theta_{\mathrm{old}}}(\mathbf{a}_t\mid\mathbf{s}_t)}
=\prod_{j=1}^{J}
\frac{p_{\theta,j}(a_{t,j}\mid\mathbf{s}_t)}
{p_{\theta_{\mathrm{old}},j}(a_{t,j}\mid\mathbf{s}_t)}.
\end{aligned}
\label{eq:chunk_ratio}
\end{equation}

\noindent\textbf{Flow-Matching Continuous Actions.}
Following continuous action modeling~\cite{black2024pi_0}, we propose \textbf{ReOPD-Flow}. At each decision step $t$, the policy generates an action chunk $\mathbf{a}_t=\mathbf{X}_{t,K}$ from Gaussian noise $\mathbf{X}_{t,0}$ through $K$ flow-matching denoising steps, with $K=5$ by default.
A two-layer MLP encoder maps each noisy action vector to one token, giving $J=H$.
At each denoising step, the backbone processes these tokens together with the multimodal prompt and a flow-timestep token to predict the velocity in action space.
We instantiate \cref{sec:reopd} using conditional denoising-transition likelihoods.
During rollouts, we uniformly select a set $\mathcal K_t$ of two distinct steps from $\{0,\ldots,K-1\}$ per decision and replace their Euler updates with Gaussian transitions to obtain tractable likelihoods.
At each step $k\in\mathcal K_t$, given the context $c_{t,k}=(\mathbf{s}_t,k,\mathbf{X}_{t,k})$, the policy samples each row $\mathbf{x}_{t,k+1,j}$ of $\mathbf{X}_{t,k+1}$ from $p_{\theta_{\mathrm{old}},j}(\cdot\mid c_{t,k})$.
All other steps and evaluation use deterministic denoising.
The recorded contexts and sampled transitions remain fixed during optimization.
The current student and fixed teacher score the same sampled transition using the conditional densities:
\begin{equation}
\begin{aligned}
p_{\theta,j}(\mathbf{x}_{t,k+1,j}\mid c_{t,k})
&=\mathcal{N}\!\left(\mathbf{x}_{t,k+1,j};\boldsymbol{\mu}_{\theta,j},\sigma_k^2\mathbf{I}\right),\\
q_j(\mathbf{x}_{t,k+1,j}\mid c_{t,k})
&=\mathcal{N}\!\left(\mathbf{x}_{t,k+1,j};\boldsymbol{\mu}_{\mathrm{tea},j},\sigma_k^2\mathbf{I}\right),
\end{aligned}
\label{eq:flow_transition}
\end{equation}
where $\boldsymbol{\mu}_{\theta,j}$ is the transition mean at position $j$ given $c_{t,k}$, including the SDE drift correction. Subscripts $\mathrm{tea}$ and $\theta_{\mathrm{old}}$ identify the teacher and rollout student.
The covariance $\sigma_k^2\mathbf{I}$ is shared across all three policies, with $\mathbf{I}$ the identity matrix and $\sigma_k^2$ set by the time grid and noise level (detailed in Appendix~\ref{sec:instantiation_details_of_reopd}).
The rollout density $p_{\theta_{\mathrm{old}},j}$ uses the same Gaussian form with the frozen student snapshot.
These densities yield the transition-specific OPD credit and likelihood ratio:
\begin{equation}
\begin{aligned}
\hat{A}_{t,k,j}^{\mathrm{OPD}}
&=\frac{
\|\mathbf{x}_{t,k+1,j}-\boldsymbol{\mu}_{\theta_{\mathrm{old}},j}\|^2
-\|\mathbf{x}_{t,k+1,j}-\boldsymbol{\mu}_{\mathrm{tea},j}\|^2
}{2\sigma_k^2},\\
\rho_{t,k}(\theta)
&=\exp\!\left(
\frac{
\|\mathbf{X}_{t,k+1}-\boldsymbol{\mu}_{\theta_{\mathrm{old}}}\|_{\mathrm{F}}^2
-\|\mathbf{X}_{t,k+1}-\boldsymbol{\mu}_{\theta}\|_{\mathrm{F}}^2
}{2\sigma_k^2}
\right).
\end{aligned}
\label{eq:flow}
\end{equation}
Here, $\|\cdot\|_{\mathrm{F}}$ denotes the Frobenius norm.
The ratio $\rho_{t,k}(\theta)$ is joint over all $J$ positions within one sampled transition at fixed $c_{t,k}$.
For each selected transition, we fuse the normalized OPD credits with the shared environmental advantage $\hat A_t^{\mathrm{RL}}$ via \cref{eq:fusion}.
We apply \cref{eq:reopd_objective} separately to each transition and average the resulting objectives over $k\in\mathcal K_t$.
This yields a transition-level surrogate for policy update.

\begin{table*}[t]
  \centering
    \caption{\textbf{Comparison on RoboTwin 2.0.} All models are independently trained on each of 12 tasks. For ReOPD, per-task results are averaged over three runs, the final average (Avg.) $\color{gray}\pm$ standard deviation (SD) is computed over the three runs of the overall mean.}
  \label{tab:robotwin_comparison}
  \vspace{-0.3cm}
  \footnotesize
  \setlength{\tabcolsep}{1.5pt}
  \renewcommand{\arraystretch}{0.95}
  \begin{tabular*}{\textwidth}{@{\hspace{4pt}\extracolsep{\fill}}l c *{13}{c}@{\hspace{4pt}}}
\toprule
\multirow[c]{3}{*}{\textbf{Models}}
  & \multirow[c]{3}{*}{\textbf{Params.}}
  & \multirow[c]{3}{*}{\shortstack[c]{\textbf{Lift}\\\textbf{Pot}}}
  & \textbf{Beat}
  & \textbf{Pick}
  & \textbf{Place}
  & \textbf{Move}
  & \textbf{Place}
  & \textbf{Place}
  & \multirow[c]{3}{*}{\shortstack[c]{\textbf{Handover}\\\textbf{Mic}}}
  & \multirow[c]{3}{*}{\shortstack[c]{\textbf{Handover}\\\textbf{Block}}}
  & \textbf{Stack}
  & \textbf{Blocks}
  & \textbf{Put}
  & \multirow[c]{3}{*}{\textbf{Avg. $\color{gray}\pm$ SD}} \\

  & &
  & \textbf{Block}
  & \textbf{Dual}
  & \textbf{Phone}
  & \textbf{Can}
  & \textbf{A2B}
  & \textbf{Empty}
  & &
  & \textbf{Bowls}
  & \textbf{Rank}
  & \textbf{Bottles}
  & \\

  & &
  & \textbf{Hammer}
  & \textbf{Bottles}
  & \textbf{Stand}
  & \textbf{Pot}
  & \textbf{Left}
  & \textbf{Cup}
  & &
  & \textbf{Two}
  & \textbf{RGB}
  & \textbf{Dustbin}
  & \\
\midrule

      \rowcolor{mygray}
      \multicolumn{15}{c}{\textit{SFT}} \\

      $\pi_0$~\cite{black2024pi_0} & 3B & 51.0 & 59.0 & 50.0 & 22.0 & 41.0 & 38.0 & 60.0 & \underline{96.0} & 39.0 & 53.0 & 45.0 & 36.0 & 49.2 \\
      RDT~\cite{liu2024rdt} & 1B & 45.0 & 22.0 & 18.0 & 13.0 & 33.0 & 21.0 & 42.0 & 95.0 & 26.0 & 42.0 & 17.0 & 26.0 & 33.3 \\
      OpenVLA-OFT~\cite{kim2025fine} & 7B & 10.1 & 28.1 & 29.7 & 17.1 & 28.1 & 37.5 & 77.3 & 45.3 & 33.1 & 40.6 & 70.2 & 42.2 & 38.3 \\

      \midrule
      \rowcolor{mygray}
      \multicolumn{15}{c}{\textit{RL / OPD}} \\

      PAPO-VLA~\cite{guo2026papovla} & 7B & 62.7 & 78.5 & 60.2 & 33.1 & 59.3 & 41.9 & 90.1 & 86.7 & 50.4 & 69.9 & 77.2 & 57.8 & 64.0 \\
      SimpleVLA-RL~\cite{li2025simplevla} & 7B & 64.1 & 87.5 & 68.3 & 39.6 & 61.2 & 45.3 & 94.2 & 89.2 & 57.8 & 75.8 & 81.3 & 60.9 & 68.8 \\
      RLinf-GRPO~\cite{zang2025rlinf} & 7B & 70.3 & \textbf{96.1} & \underline{93.0} & - & 83.6 & - & \underline{94.5} & - & 70.3 & - & - & - & - \\
      VLA-OPD~\cite{zhong2026vlaopd} & 7B & - & - & 66.4 & - & - & - & 90.6 & - & 52.3 & 75.0 & - & - & - \\

      \midrule
      \rowcolor{mygray}
      \multicolumn{15}{c}{\textit{Ours}} \\

      \textbf{ReOPD-OFT} & 1B & \underline{76.0} & 87.5 & \textbf{93.8} & \underline{72.1} & \textbf{87.5} & \underline{72.1} & 93.0 & 89.8 & \underline{77.1} & \textbf{93.2} & \textbf{91.7} & \underline{77.6} & $\underline{84.3} \color{gray}\pm 2.1$ \\
      \textbf{ReOPD-Flow} & 1B & \textbf{86.5} & \underline{89.1} & \underline{93.0} & \textbf{79.2} & \underline{85.9} & \textbf{73.2} & \textbf{95.3} & \textbf{97.7} & \textbf{80.7} & \underline{90.4} & \underline{90.4} & \textbf{81.5} & $\mathbf{86.9} \color{gray}\pm 2.0$ \\

      \bottomrule
  \end{tabular*}
\end{table*}

\begin{table}[t]
    \centering
    \caption{\textbf{Comparison on LIBERO.} We report per-suite results averaged over three runs; the final average (Avg.) $\color{gray}\pm$ standard deviation (SD) is computed over the three runs of the overall mean. }
    \label{tab:libero_comparison}
    \vspace{-0.3cm}
    \footnotesize
    \setlength{\tabcolsep}{1pt}
    \renewcommand{\arraystretch}{0.95}
    \begin{tabular*}{\columnwidth}{@{\hspace{4pt}\extracolsep{\fill}}l c c c c c c@{\hspace{4pt}}}
        \toprule
        \textbf{Models} & \textbf{Params.} & \textbf{Spatial} & \textbf{Object} & \textbf{Goal} & \textbf{Long} & \textbf{Avg. $\color{gray}\pm$ SD} \\
        \midrule
        \rowcolor{mygray}
        \multicolumn{7}{c}{\textit{SFT}} \\
        SmolVLA~\cite{shukor2025smolvla} & 2B & 93.0 & 94.0 & 91.0 & 77.0 & 88.8 \\
        $\pi_{0.5}$~\cite{intelligence2025pi_} & 3B & 98.8 & 98.2 & 98.0 & 92.4 & 96.9 \\
        GR00T-N1.7~\cite{nvidia2026gr00tn17} & 3B & 97.6 & 98.4 & 97.6 & 94.4 & 97.0 \\
        OpenVLA-OFT~\cite{kim2025fine} & 7B & 97.6 & 98.4 & 97.9 & 94.5 & 97.1 \\
        \midrule
        \rowcolor{mygray}
        \multicolumn{7}{c}{\textit{RL / OPD}} \\
        PAPO-VLA~\cite{guo2026papovla} & 7B & 93.0 & 98.0 & 98.0 & 94.0 & 95.8 \\
        SimpleVLA-RL~\cite{li2025simplevla} & 7B & 98.2 & 98.7 & 98.8 & 91.7 & 96.9 \\
        RLinf-GRPO~\cite{zang2025rlinf} & 7B & 98.9 & 99.7 & 98.3 & 93.6 & 97.6 \\
        $\pi_{\mathrm{RL}}$~\cite{chen2025pirl} & 3B & \textbf{99.6} & \textbf{100.0} & \textbf{99.6} & 94.0 & \underline{98.3} \\
        VLA-OPD~\cite{zhong2026vlaopd} & 7B & 93.4 & 95.3 & 94.5 & 90.2 & 93.4 \\
        \midrule
        \rowcolor{mygray}
        \multicolumn{7}{c}{\textit{Ours}} \\
        \textbf{ReOPD-OFT} & 1B & 98.5 & \underline{99.9} & \underline{99.5} & \underline{95.2} & $\underline{98.3} \color{gray}\pm 0.2$ \\
        \textbf{ReOPD-Flow} & 1B & \underline{99.1} & \underline{99.9} & \textbf{99.6} & \textbf{95.6} & $\mathbf{98.6} \color{gray}\pm 0.1$ \\
        \bottomrule
    \end{tabular*}
\end{table}

\subsection{Human-in-the-Loop ReOPD}
\label{sec:hil}
We extend the parallel discrete instantiation (ReOPD-OFT) with human-in-the-loop (HIL) corrections for efficient real-world robot learning.
During rollout, an operator can take over the robot and later return control to the student policy.
The operator labels each episode with a sparse terminal reward and ensures that all human-assisted trajectories end successfully.
Executed human actions are grouped into $H$-step chunks $\mathbf{a}^{\mathrm{h}}_t$, each paired with its starting observation $\mathbf{s}_t$.
Using the student's action tokenizer, we normalize and discretize each chunk into $J=H\times d_a$ tokens $a^{\mathrm{h}}_{t,j}$ in the same $B$-bin action space, as shown in Figure \ref{fig:method} (c).
Under \cref{eq:oft}, the current and frozen student policies score the same executed human tokens, yielding the chunk-level ratio in \cref{eq:chunk_ratio} evaluated on $\mathbf{a}^{\mathrm{h}}_t$.
The frozen student probabilities serve as a fixed reference for clipping human-action updates.

We compute environmental advantages from terminal rewards and value estimates as in \cref{sec:reopd}.
To prioritize trusted human corrections, we assign every human chunk the maximum environmental advantage in the current rollout batch, $\hat{A}_t^{\mathrm{h}}=\max_{i\in\mathcal{B}}\hat{A}_i^{\mathrm{RL}}$, where $\mathcal{B}$ contains all chunk-level decisions in the batch.
This credit is computed after batch standardization and remains fixed during optimization.
Human actions receive no teacher credit and bypass the fusion in \cref{eq:fusion}.
We update them via \cref{eq:reopd_objective}, substituting $\hat{A}_t^{\mathrm{h}}$ for $\hat{A}_{t,j}^{\mathrm{ReOPD}}$ at every position in each human chunk, while autonomous actions retain their ReOPD credits.

\section{Experiments}

Following prior works \cite{chen2026last,liu2026last}, ReOPD policy models are first pre-trained on a custom-designed dataset, as detailed in Appendix~\ref{sec:dataset_details}. We then systematically evaluate ReOPD across the following experimental settings.

\subsection{Simulation Experiment}
\label{sec:sim}

\noindent\textbf{Settings.}
We evaluate ReOPD-OFT and ReOPD-Flow on two simulation benchmarks, LIBERO~\cite{liu2023libero} and RoboTwin 2.0~\cite{chen2025robotwin}.
LIBERO consists of four task suites, each containing 10 tasks, evaluated on a single-arm Franka Panda robot. For RoboTwin 2.0, we follow SimpleVLA-RL~\cite{li2025simplevla} and evaluate 12 tasks using a dual-arm Agilex Piper robot.
Following prior works~\cite{li2025simplevla,chen2025pirl,zang2025rlinf}, we perform SFT warm-up before online post-training on both benchmarks and evaluate each task over 50 trials on LIBERO and 128 trials on RoboTwin 2.0.
Our models use single-view observations at a resolution of $256 \times 256$.
For ReOPD, the 4B teacher is trained via supervised fine-tuning on the full dataset.
More baseline and training details are provided in Appendix~\ref{sec:training_details}.

\begin{table*}[t]
    \centering
    \caption{\textbf{Real-World Performance.} Success rates (\%) in the original scene (Orig.) and object (Obj.), lighting (Light.), background (Bg.) generalization.
Each task and setting uses three runs of 10 trials with results report average (Avg.) $\color{gray}\pm$ standard deviation (SD) across runs.}
    \label{tab:real_world_generalization}
    \vspace{-0.3cm}
    \begingroup
    \footnotesize
    \setlength{\tabcolsep}{2.5pt}
    \renewcommand{\arraystretch}{1.2}
    \resizebox{\textwidth}{!}{\begin{tabular}{l *{16}{c} cc}
        \toprule
        \multirow[c]{2}{*}{\textbf{Models}}
        & \multicolumn{4}{c}{\textbf{Place Shoes into Boxes}}
        & \multicolumn{4}{c}{\textbf{Unscrew the Bottle Cap}}
        & \multicolumn{4}{c}{\textbf{Insert and Tighten Screw}}
        & \multicolumn{4}{c}{\textbf{Fold the T-shirt}}
        & \textbf{In-domain}
        & \textbf{Generalization} \\
        \cmidrule(lr){2-5}\cmidrule(lr){6-9}
        \cmidrule(lr){10-13}\cmidrule(lr){14-17}
        \cmidrule(lr){18-18}\cmidrule(lr){19-19}
        & Orig. & Obj. & Light. & Bg.
        & Orig. & Obj. & Light. & Bg.
        & Orig. & Obj. & Light. & Bg.
        & Orig. & Obj. & Light. & Bg.
        & Avg. $\color{gray}\pm$ SD & Avg. $\color{gray}\pm$ SD \\
        \midrule
        $\pi_{0.5}$~\cite{intelligence2025pi_}
        & 80.0 & 76.7 & 63.3 & 76.7
        & 73.3 & 70.0 & 66.7 & 70.0
        & 33.3 & 20.0 & 26.7 & 30.0
        & 60.0 & 43.3 & 56.7 & \textbf{53.3}
        & $61.7 \color{gray}\pm 5.8$ & $54.4 \color{gray}\pm 4.3$ \\

        ConRFT~\cite{chen2025conrft}
        & 63.3 & 60.0 & 56.7 & 50.0
        & 70.0 & 66.7 & 70.0 & 63.3
        & 16.7 & 10.0 & 6.7 & 6.7
        & 10.0 & 6.7 & 6.7 & 3.3
        & $40.0 \color{gray}\pm 9.0$ & $33.9 \color{gray}\pm 7.5$ \\

        RL-Token~\cite{xu2026rltoken}
        & 76.7 & 70.0 & 70.0 & 73.3
        & 80.0 & 80.0 & 73.3 & 70.0
        & 50.0 & 40.0 & 50.0 & 46.7
        & 56.7 & 50.0 & 50.0 & 43.3
        & $65.8 \color{gray}\pm 10.1$ & $59.7 \color{gray}\pm 2.9$ \\

        \midrule

        \textbf{Teacher}
        & 76.7 & 66.7 & 70.0 & 73.3
        & 70.0 & 66.7 & 66.7 & 70.0
        & 30.0 & 23.3 & 20.0 & 23.3
        & 50.0 & 36.7 & 50.0 & 43.3
        & $56.7 \color{gray}\pm 5.2$ & $50.8 \color{gray}\pm 4.6$ \\

        \textbf{HIL-ReOPD}
        & \textbf{86.7} & \textbf{83.3} & \textbf{76.7} & \textbf{86.7}
        & \textbf{93.3} & \textbf{93.3} & \textbf{83.3} & \textbf{90.0}
        & \textbf{60.0} & \textbf{53.3} & \textbf{60.0} & \textbf{56.7}
        & \textbf{63.3} & \textbf{63.3} & \textbf{60.0} & \textbf{53.3}
        & $\mathbf{75.8} \color{gray}\pm 5.2$ & $\mathbf{71.7} \color{gray}\pm 3.8$ \\
        \bottomrule
    \end{tabular}}
    \endgroup
    \vspace{-0.3cm}
\end{table*}

\begin{figure*}[t]
    \centering
    \vspace{-0.1cm}
    \includegraphics[width=\textwidth]{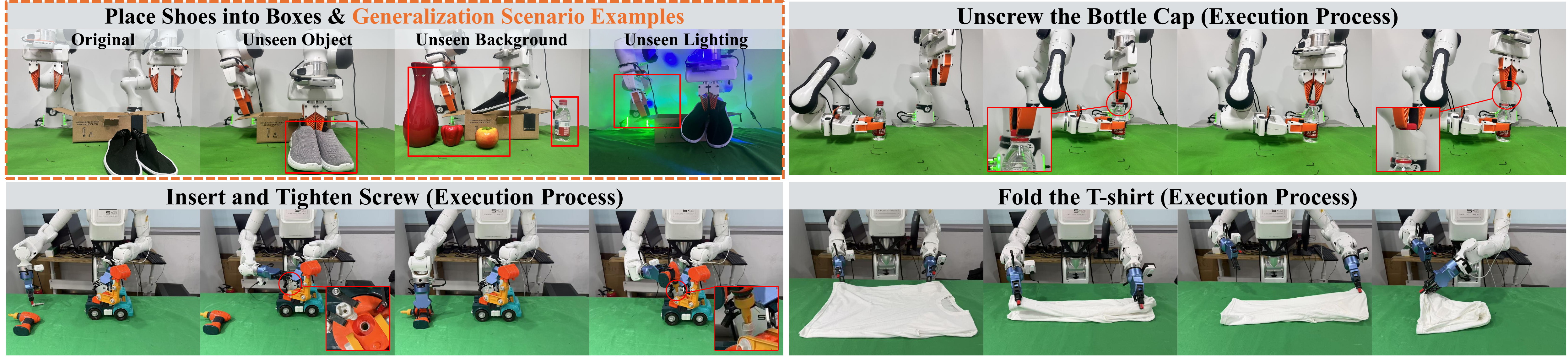}
    \vspace{-0.7cm}
    \caption{\textbf{Visualization of Real-World Generalization Settings for the First Task and Execution Process for the Other Three Tasks.}}
    \label{fig:main_real_world}
    \vspace{-0.35cm}
\end{figure*}

\noindent\textbf{Result Analysis.}
On LIBERO (Table \ref{tab:libero_comparison}), ReOPD-OFT and ReOPD-Flow achieve average success rates of 98.3\% and 98.6\%, respectively, matching or exceeding larger baselines with only 1B parameters. Compared with the 7B VLA-OPD baseline, the two variants improve average success by 4.9 and 5.2 percentage points, respectively. ReOPD-Flow also achieves the highest reported success rate on LIBERO-Long (95.6\%), demonstrating strong performance on long-horizon tasks. On RoboTwin 2.0 (Table \ref{tab:robotwin_comparison}), ReOPD-Flow achieves the highest average success rate of 86.9\%, outperforming the 7B SimpleVLA-RL baseline by 18.1 percentage points. ReOPD-OFT follows with the second-highest average success rate of 84.3\%. Both 1B students also surpass their corresponding 4B SFT teachers, which achieve average success rates of 72.1\% (OFT) and 74.5\% (Flow). Detailed teacher results are provided in Appendix~\ref{sec:additional_quantitative_analysis}. These results demonstrate the effectiveness of ReOPD across different policy architectures and both single-arm and dual-arm settings.

\subsection{Real-World Experiment}
\label{sec:real_world}

\noindent\textbf{Settings.}
We evaluate all methods on four real-world manipulation tasks across two dual-arm robot platforms. All methods use RGB observations from three camera views, each at a resolution of $256 \times 256$. On Franka, the tasks are (1) \textit{Place Shoes into Boxes}, which requires placing both shoes of a pair into boxes, and (2) \textit{Unscrew the Bottle Cap}, which requires fully unscrewing and removing the cap. On Tianji, the tasks are (3) \textit{Insert and Tighten Screw}, which requires inserting a screw into a toy and tightening it with a tool, and (4) \textit{Fold the T-shirt}, which requires completing two prescribed folding motions. A trial succeeds only when all task requirements are met.

For each Franka task, we collect 100 demonstration trajectories using a SpaceMouse and use 30 for student SFT warm-up. For each Tianji task, we collect 200 demonstrations using the PICO VR teleoperation platform and use 50 for student SFT warm-up. Teacher models and SFT baselines are trained on the full demonstration dataset for each task. For all RL-based methods, including HIL-ReOPD, we limit online interaction to at most 100 trajectories per Franka task and 200 per Tianji task, matching the number of demonstrations used by the corresponding SFT baselines. Human interventions during online training use the same teleoperation interfaces as demonstration collection.

We compare HIL-ReOPD with one SFT ($\pi_{0.5}$~\cite{intelligence2025pi_}) and two RL baselines (ConRFT~\cite{chen2025conrft} and RL-Token~\cite{xu2026rltoken}) under four settings: the original scene and variations in objects, backgrounds, and lighting.
Each model is evaluated in three batches of 10 trials per task and setting. We report mean success rates, with sample standard deviations across the three batch averages only for the in-domain and generalization aggregates.
We omit an OPD baseline because the implementation of VLA-OPD~\cite{zhong2026vlaopd} was not publicly available at the time of our experiments.
Additional data collection, baseline, and training details are provided in Appendix~\ref{sec:training_details}.

\noindent\textbf{Result Analysis.}
We present the real-world results in Table~\ref{tab:real_world_generalization}. HIL-ReOPD achieves the best overall performance, reaching 75.8\% in-domain success and 71.7\% average success under generalization, outperforming all baselines. Notably, it consistently improves performance across different tasks and environmental variations, demonstrating its effectiveness in real-world manipulation and robustness to changes in objects, lighting, and backgrounds. In terms of inference efficiency, HIL-ReOPD achieves a model inference latency of only 37.6 ms, making it 2.1$\times$ faster than the teacher model, as shown in Figure \ref{fig:teaser} (d). These results highlight the effectiveness of HIL-ReOPD in balancing task performance and inference efficiency. Task execution visualizations are provided in Figure \ref{fig:main_real_world}, with additional visualizations and failure cases for Franka and Tianji in Appendices~\ref{sec:additional_qualitative_analysis} and~\ref{sec:failure_case_analysis}, respectively. Further analysis of human interventions is provided in Appendix~\ref{sec:additional_quantitative_analysis}.

\begin{figure*}[t]
    \centering
    \includegraphics[width=\textwidth]{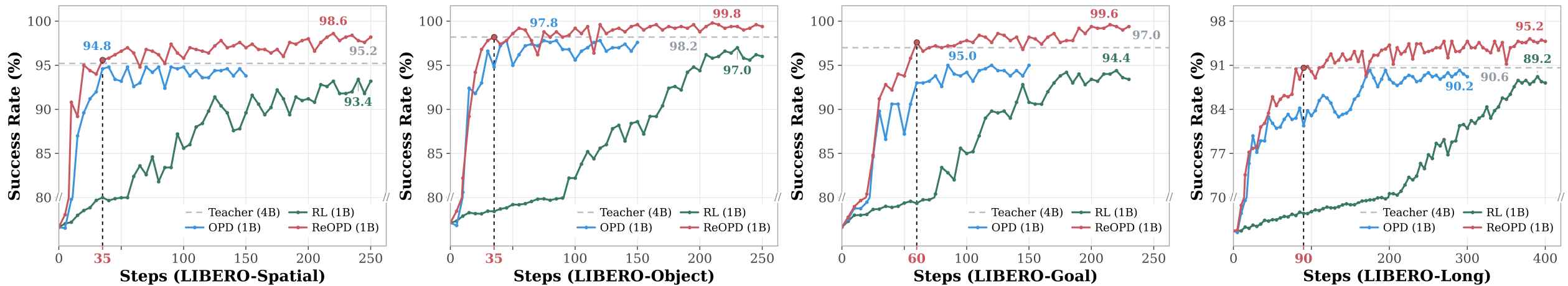}
    \vspace{1mm}
    \includegraphics[width=\textwidth]{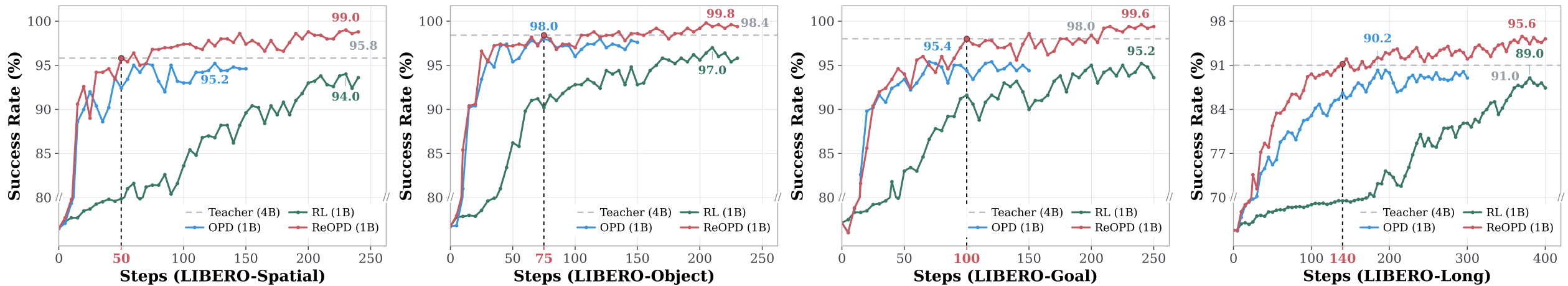}
    \vspace{-0.8cm}
    \caption{\textbf{Comparison of RL, OPD, and ReOPD on LIBERO.} Single-run success rates versus training steps for 1B parallel discrete (top) and flow-matching (bottom) policies. Horizontal dashed lines indicate 4B SFT teacher performance.}
    \label{fig:main_results}
    \vspace{-0.1cm}
\end{figure*}

\begin{figure*}[t]
    \centering
    \includegraphics[width=\textwidth]{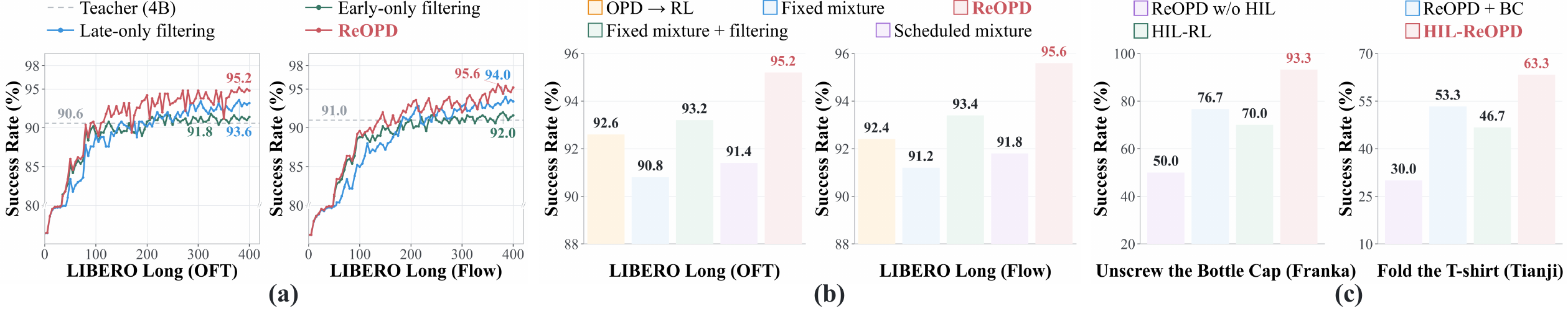}
    \vspace{-0.9cm}
    \caption{\textbf{Ablation Studies on (a) Stage Filtering, (b) Reinforced Consensus, and (c) the Human-in-the-Loop Extension of ReOPD.}}
    \label{fig:main_ablation}
    \vspace{-0.3cm}
\end{figure*}

\subsection{Ablation Studies}
\label{sec:ablation}
We examine three aspects of ReOPD: its benefits over RL and OPD, the effectiveness of stage-adaptive reinforced consensus, and the contribution of its human-in-the-loop extension. More ablations are provided in Appendix~\ref{sec:additional_quantitative_analysis}.

\noindent\textbf{Comparison with RL and OPD.}
Figure~\ref{fig:main_results} compares RL, OPD, and ReOPD for 1B students across the four LIBERO suites, with the corresponding 4B SFT teachers as references. 
RL improves slowly under sparse rewards, whereas OPD makes rapid initial progress but subsequently plateaus.
Both ReOPD-OFT and ReOPD-Flow combine rapid early learning with continued improvement, ultimately exceeding their teachers.
On LIBERO-Long, ReOPD-OFT and ReOPD-Flow reach success rates of 95.2\% and 95.6\%, respectively, compared with 89.2\% and 89.0\% for their RL counterparts.
These curves support the benefit of combining dense teacher guidance with environmental feedback to improve both learning efficiency and task performance.

\noindent\textbf{Design of Stage-Adaptive Reinforced Consensus.}
We compare Full ReOPD against four variants on LIBERO-Long for both ReOPD-OFT and ReOPD-Flow.
\ding{172} \emph{Fixed mixture} combines normalized teacher credits and RL advantages with equal fixed weights of $0.5$.
\ding{173} \emph{Fixed mixture + filtering} applies the leader-follower filtering rule in \cref{eq:fusion} while retaining equal weights.
\ding{174} \emph{Scheduled mixture} follows \cref{eq:schedule} but directly combines the weighted credits without conflict filtering.
\ding{175} \emph{OPD $\rightarrow$ RL} uses pure OPD before switching to pure RL at normalized training progress $\phi$.
As shown in Figure \ref{fig:main_ablation} (b), all variants underperform ReOPD on both action representations, demonstrating the importance of jointly incorporating stage-adaptive scheduling and conflict filtering.

To distinguish the roles of filtering at different stages, we compare \ding{172} \emph{Early-only filtering}, \ding{173} \emph{Late-only filtering}, with \emph{Full ReOPD}.
Early-only filtering suppresses conflicting RL advantages only while $\alpha_n>1/2$; late-only filtering suppresses conflicting teacher credits only while $\alpha_n\leq1/2$.
When filtering is disabled, both credits contribute through their unfiltered weighted sum.
The learning curves in Figure \ref{fig:main_ablation} (a) assess the contribution of early filtering to initial learning and late filtering to continued improvement.

\noindent\textbf{Human-in-the-Loop Extension of ReOPD.}
On two real-world tasks spanning two distinct embodiments, as shown in Figure \ref{fig:main_ablation} (c), we compare HIL-ReOPD against three variants under the same student initialization and online trajectory budget.
\ding{172} \emph{ReOPD w/o HIL} learns exclusively from autonomous rollouts without human interventions.
\ding{173} \emph{ReOPD + BC} combines ReOPD on autonomous actions with behavior cloning on human corrections.
\ding{174} \emph{HIL-RL} uses RL for autonomous actions and our advantage-based update rule for human corrections, without teacher guidance.
The success rates show that learning without human interventions barely converges, while HIL-RL improves slowly. HIL-ReOPD consistently outperforms direct behavior cloning, demonstrating more effective utilization of human corrections.

\section{Conclusion}

This work presents ReOPD, a post-training framework that enables fast and effective training of VLA models. By adaptively coordinating teacher guidance and environmental feedback, ReOPD leverages their complementary strengths through a leader-follower mechanism, using teacher supervision to accelerate early learning and progressively shifting toward environment-driven optimization for further improvement. This paradigm extends naturally to both parallel discrete and continuous action policies, and further supports human-in-the-loop integration for real-world robot learning. Experiments in simulation and real-world settings demonstrate consistent gains in learning efficiency, task performance, and generalization, with 1B student policies surpassing their 4B teachers. We further discuss the limitations of our approach and potential future directions in Appendix~\ref{sec:further_discussion}.

\section*{LLM Usage Statement}
We used AI tools (Chatgpt) at a \textbf{minimal} level and \emph{only} for linguistic polishing (grammar, spelling, punctuation, and minor word-choice/style edits). The tools did \textbf{not} change the original meaning, nor did they introduce any new ideas, claims, content, data, code, figures, analyses, or results. All technical contributions and writing decisions were authored and verified by the authors, and no confidential or proprietary data were provided to AI services.
{
    \small
    \bibliographystyle{ieeenat_fullname}
    \bibliography{main}

@article{schulman2017proximal,
  title={Proximal policy optimization algorithms},
  author={Schulman, John and Wolski, Filip and Dhariwal, Prafulla and Radford, Alec and Klimov, Oleg},
  journal={arXiv preprint arXiv:1707.06347},
  year={2017}
}

@article{chen2025robotwin,
  title={Robotwin 2.0: A scalable data generator and benchmark with strong domain randomization for robust bimanual robotic manipulation},
  author={Chen, Tianxing and Chen, Zanxin and Chen, Baijun and Cai, Zijian and Liu, Yibin and Li, Zixuan and Liang, Qiwei and Lin, Xianliang and Ge, Yiheng and Gu, Zhenyu and others},
  journal={arXiv preprint arXiv:2506.18088},
  year={2025}
}

@article{wu2024robomind,
  title={Robomind: Benchmark on multi-embodiment intelligence normative data for robot manipulation},
  author={Wu, Kun and Hou, Chengkai and Liu, Jiaming and Che, Zhengping and Ju, Xiaozhu and Yang, Zhuqin and Li, Meng and Zhao, Yinuo and Xu, Zhiyuan and Yang, Guang and others},
  journal={arXiv preprint arXiv:2412.13877},
  year={2024}
}

@article{tschannen2025siglip,
  title={Siglip 2: Multilingual vision-language encoders with improved semantic understanding, localization, and dense features},
  author={Tschannen, Michael and Gritsenko, Alexey and Wang, Xiao and Naeem, Muhammad Ferjad and Alabdulmohsin, Ibrahim and Parthasarathy, Nikhil and Evans, Talfan and Beyer, Lucas and Xia, Ye and Mustafa, Basil and others},
  journal={arXiv preprint arXiv:2502.14786},
  year={2025}
}

@inproceedings{jang2022bc,
  title={Bc-z: Zero-shot task generalization with robotic imitation learning},
  author={Jang, Eric and Irpan, Alex and Khansari, Mohi and Kappler, Daniel and Ebert, Frederik and Lynch, Corey and Levine, Sergey and Finn, Chelsea},
  booktitle={Conference on Robot Learning},
  pages={991--1002},
  year={2022},
  organization={PMLR}
}

@article{yuan2026vision,
  title={Vision-opd: Learning to see fine details for multimodal llms via on-policy self-distillation},
  author={Yuan, Qianhao and Lou, Jie and Yu, Xing and Lin, Hongyu and Sun, Le and Han, Xianpei and Lu, Yaojie},
  journal={arXiv preprint arXiv:2605.18740},
  year={2026}
}

@inproceedings{jang2026stable,
  title={Stable on-policy distillation through adaptive target reformulation},
  author={Jang, Ijun and Yeom, Jewon and Yeo, Juan and Lim, Hyunggyu and Kim, Taesup},
  booktitle={Findings of the Association for Computational Linguistics: ACL 2026},
  pages={42217--42227},
  year={2026}
}

@article{oh2026kl,
  title={KL for a KL: On-Policy Distillation with Control Variate Baseline},
  author={Oh, Minjae and Song, Sangjun and Choi, Gyubin and Choi, Yunho and Jo, Yohan},
  journal={arXiv preprint arXiv:2605.07865},
  year={2026}
}

@misc{nvidia2026gr00tn17,
  title        = {{NVIDIA Isaac GR00T N1.7}: Open Reasoning {VLA} Model for Humanoid Robots},
  author       = {{NVIDIA}},
  howpublished = {\url{https://huggingface.co/blog/nvidia/gr00t-n1-7}},
  note         = {Hugging Face blog post by E. Llontop and K. Vadrevu, April 17, 2026. Model: \url{https://huggingface.co/nvidia/GR00T-N1.7-3B}},
  month        = apr,
  year         = {2026}
}

@misc{BerkeleyUR5Website,
  title = {Berkeley {UR5} Demonstration Dataset},
  author = {Lawrence Yunliang Chen and Simeon Adebola and Ken Goldberg},
  howpublished = {\url{https://sites.google.com/view/berkeley-ur5/home}},
}

@article{gu2023minillm,
  title={Minillm: On-policy distillation of large language models},
  author={Gu, Yuxian and Dong, Li and Wei, Furu and Huang, Minlie},
  journal={arXiv preprint arXiv:2306.08543},
  year={2023}
}

@article{schulman2015high,
  title={High-dimensional continuous control using generalized advantage estimation},
  author={Schulman, John and Moritz, Philipp and Levine, Sergey and Jordan, Michael and Abbeel, Pieter},
  journal={arXiv preprint arXiv:1506.02438},
  year={2015}
}

@inproceedings{ebert2022bridge,
  title={Bridge data: Boosting generalization of robotic skills with cross-domain datasets},
  author={Ebert, Frederik and Yang, Yanlai and Schmeckpeper, Karl and Bucher, Bernadette and Georgakis, Georgios and Daniilidis, Kostas and Finn, Chelsea and Levine, Sergey},
  booktitle={RSS},
  year={2022}
}

@misc{walke2023bridgedata,
      title={BridgeData V2: A Dataset for Robot Learning at Scale}, 
      author={Homer Walke and Kevin Black and Abraham Lee and Moo Jin Kim and Max Du and Chongyi Zheng and Tony Zhao and Philippe Hansen-Estruch and Quan Vuong and Andre He and Vivek Myers and Kuan Fang and Chelsea Finn and Sergey Levine},
      year={2023},
      eprint={2308.12952},
      archivePrefix={arXiv},
      primaryClass={cs.RO}
}

@article{padalkar2023guided,
  title={A guided reinforcement learning approach using shared control templates for learning manipulation skills in the real world},
  author={Padalkar, Abhishek and Quere, Gabriel and Raffin, Antonin and Silv{\'e}rio, Jo{\~a}o and Stulp, Freek},
  year={2023}
}

@misc{shafiullah2023dobbe,
    title={On Bringing Robots Home}, 
    author={Nur Muhammad Mahi Shafiullah and Anant Rai and Haritheja Etukuru and Yiqian Liu and Ishan Misra and Soumith Chintala and Lerrel Pinto},
    year={2023},
    eprint={2311.16098},
    archivePrefix={arXiv},
    primaryClass={cs.RO}
}

@misc{luo2023fmb,
  title = {{FMB}: A Functional Manipulation Benchmark for Generalizable Robotic Learning},
  author={Jianlan Luo and Charles Xu and Fangchen Liu and Liam Tan and Zipeng Lin and Jeffrey Wu and Pieter Abbeel and Sergey Levine},
  year={2023},
  howpublished = {\url{https://functional-manipulation-benchmark.github.io}},
}

@misc{dass2023jacoplay,
  author = {Dass, Shivin and Yapeter, Jullian and Zhang, Jesse and Zhang, Jiahui
            and Pertsch, Karl and Nikolaidis, Stefanos and Lim, Joseph J.},
  title = {{CLVR} Jaco Play Dataset},
  url = {https://github.com/clvrai/clvr_jaco_play_dataset},
  version = {1.0.0},
  year = {2023}
}

@article{kalashnikov2018qt,
  title={{QT}-{O}pt: Scalable deep reinforcement learning for vision-based robotic manipulation},
  author={Kalashnikov, Dmitry and Irpan, Alex and Pastor, Peter and Ibarz, Julian and Herzog, Alexander and Jang, Eric and Quillen, Deirdre and Holly, Ethan and Kalakrishnan, Mrinal and Vanhoucke, Vincent and others},
  journal={arXiv preprint arXiv:1806.10293},
  year={2018}
}

@article{lynch2023interactive,
  title={Interactive language: Talking to robots in real time},
  author={Lynch, Corey and Wahid, Ayzaan and Tompson, Jonathan and Ding, Tianli and Betker, James and Baruch, Robert and Armstrong, Travis and Florence, Pete},
  journal={IEEE Robotics and Automation Letters},
  year={2023},
  publisher={IEEE}
}

@misc{gu2023maniskill2unifiedbenchmarkgeneralizable,
      title={ManiSkill2: A Unified Benchmark for Generalizable Manipulation Skills}, 
      author={Jiayuan Gu and Fanbo Xiang and Xuanlin Li and Zhan Ling and Xiqiang Liu and Tongzhou Mu and Yihe Tang and Stone Tao and Xinyue Wei and Yunchao Yao and Xiaodi Yuan and Pengwei Xie and Zhiao Huang and Rui Chen and Hao Su},
      year={2023},
      eprint={2302.04659},
      archivePrefix={arXiv},
      primaryClass={cs.RO},
      url={https://arxiv.org/abs/2302.04659}, 
}

@article{cui2022play,
  title   = {From Play to Policy: Conditional Behavior Generation from Uncurated Robot Data},
  author  = {Cui, Zichen Jeff and Wang, Yibin and Shafiullah, Nur Muhammad Mahi and Pinto, Lerrel},
  journal = {arXiv preprint arXiv:2210.10047},
  year    = {2022}
}

@inproceedings{dasari2020robonet,
  title={RoboNet: Large-Scale Multi-Robot Learning},
  author={Dasari, Sudeep and Ebert, Frederik and Tian, Stephen and Nair, Suraj and Bucher, Bernadette and Schmeckpeper, Karl and Singh, Siddharth and Levine, Sergey and Finn, Chelsea},
  booktitle={Conference on Robot Learning},
  pages={885--897},
  year={2020},
  organization={PMLR}
}

@inproceedings{
kumar2023robohive,
title={RoboHive: A Unified Framework for Robot Learning},
author={Vikash Kumar and Rutav Shah and Gaoyue Zhou and Vincent Moens and Vittorio Caggiano and Abhishek Gupta and Aravind Rajeswaran},
booktitle={Thirty-seventh Conference on Neural Information Processing Systems Datasets and Benchmarks Track},
year={2023}
}

@article{DBLP:journals/corr/abs-1811-02790,
  author       = {Ajay Mandlekar and
                  Yuke Zhu and
                  Animesh Garg and
                  Jonathan Booher and
                  Max Spero and
                  Albert Tung and
                  Julian Gao and
                  John Emmons and
                  Anchit Gupta and
                  Emre Orbay and
                  Silvio Savarese and
                  Li Fei{-}Fei},
  title        = {{R}obo{T}urk: {A} Crowdsourcing Platform for Robotic Skill Learning through
                  Imitation},
  journal      = {CoRR},
  volume       = {abs/1811.02790},
  year         = {2018},
  eprinttype    = {arXiv},
  eprint       = {1811.02790},
  bibsource    = {dblp computer science bibliography, https://dblp.org}
}

@article{belkhale2023hydra,
 title={HYDRA: Hybrid Robot Actions for Imitation Learning},
 author={Belkhale, Suneel and Cui, Yuchen and Sadigh, Dorsa},
 journal={arxiv},
 year={2023}
}

@inproceedings{rosetebeas2022latent,
author = {Erick Rosete-Beas and Oier Mees and Gabriel Kalweit and Joschka Boedecker and Wolfram Burgard},
title = {Latent Plans for Task Agnostic Offline Reinforcement Learning},
booktitle = {Proceedings of the 6th Conference on Robot Learning (CoRL)},
year = {2022}
}

@inproceedings{mees2023grounding,
  title={Grounding  Language  with  Visual  Affordances  over  Unstructured  Data},
  author={Oier Mees and Jessica Borja-Diaz and Wolfram Burgard},
  booktitle = {Proceedings of the IEEE International Conference on Robotics and Automation (ICRA)},
  year={2023},
  address = {London, UK}
}

@inproceedings{luo2024serl,
  title={Serl: A software suite for sample-efficient robotic reinforcement learning},
  author={Luo, Jianlan and Hu, Zheyuan and Xu, Charles and Tan, You Liang and Berg, Jacob and Sharma, Archit and Schaal, Stefan and Finn, Chelsea and Gupta, Abhishek and Levine, Sergey},
  booktitle={2024 IEEE International Conference on Robotics and Automation (ICRA)},
  pages={16961--16969},
  year={2024},
  organization={IEEE}
}

@article{luo2025precise,
  title={Precise and dexterous robotic manipulation via human-in-the-loop reinforcement learning},
  author={Luo, Jianlan and Xu, Charles and Wu, Jeffrey and Levine, Sergey},
  journal={Science Robotics},
  volume={10},
  number={105},
  pages={eads5033},
  year={2025},
  publisher={American Association for the Advancement of Science}
}

@article{loshchilov2017decoupled,
  title={Decoupled weight decay regularization},
  author={Loshchilov, Ilya and Hutter, Frank},
  journal={arXiv preprint arXiv:1711.05101},
  year={2017}
}

@Misc{accelerate,
  title =        {Accelerate: Training and inference at scale made simple, efficient and adaptable.},
  author =       {Sylvain Gugger and Lysandre Debut and Thomas Wolf and Philipp Schmid and Zachary Mueller and Sourab Mangrulkar and Marc Sun and Benjamin Bossan},
  howpublished = {\url{https://github.com/huggingface/accelerate}},
  year =         {2022}
}

@misc{zhou2023train,
      title={Train Offline, Test Online: A Real Robot Learning Benchmark}, 
      author={Gaoyue Zhou and Victoria Dean and Mohan Kumar Srirama and Aravind Rajeswaran and Jyothish Pari and Kyle Hatch and Aryan Jain and Tianhe Yu and Pieter Abbeel and Lerrel Pinto and Chelsea Finn and Abhinav Gupta},
      year={2023},
      eprint={2306.00942},
      archivePrefix={arXiv},
      primaryClass={cs.RO}
}

@misc{oh2023pr2utokyodatasets,
  author={Jihoon Oh and Naoaki Kanazawa and Kento Kawaharazuka},
  title={X-Embodiment U-Tokyo PR2 Datasets},
  year={2023},
  url={https://github.com/ojh6404/rlds_dataset_builder},
}

@misc{matsushima2023weblab,
  title={Weblab xArm Dataset},
  author={Tatsuya Matsushima and Hiroki Furuta and Yusuke Iwasawa and Yutaka Matsuo},
  year={2023},
}

@inproceedings{rt12022arxiv,
    title={RT-1: Robotics Transformer for Real-World Control at Scale},
    author={Anthony	Brohan and  Noah Brown and  Justice Carbajal and  Yevgen Chebotar and  Joseph Dabis and  Chelsea Finn and  Keerthana Gopalakrishnan and  Karol Hausman and  Alex Herzog and  Jasmine Hsu and  Julian Ibarz and others},
    booktitle={arXiv preprint arXiv:2212.06817},
    year={2022}
}

@inproceedings{heo2023furniturebench,
  title={FurnitureBench: Reproducible Real-World Benchmark for Long-Horizon Complex Manipulation},
  author={Minho Heo and Youngwoon Lee and Doohyun Lee and Joseph J. Lim},
  booktitle={Robotics: Science and Systems},
  year={2023}
}

@article{mendonca2023structured,
  title={Structured World Models from Human Videos},
  author={Mendonca, Russell and Bahl, Shikhar and Pathak, Deepak},
  journal={CoRL},
  year={2023}
}

@inproceedings{sheng2025hybridflow,
  title={Hybridflow: A flexible and efficient rlhf framework},
  author={Sheng, Guangming and Zhang, Chi and Ye, Zilingfeng and Wu, Xibin and Zhang, Wang and Zhang, Ru and Peng, Yanghua and Lin, Haibin and Wu, Chuan},
  booktitle={Proceedings of the Twentieth European Conference on Computer Systems},
  pages={1279--1297},
  year={2025}
}

@article{khazatsky2024droid,
  title={Droid: A large-scale in-the-wild robot manipulation dataset},
  author={Khazatsky, Alexander and Pertsch, Karl and Nair, Suraj and Balakrishna, Ashwin and Dasari, Sudeep and Karamcheti, Siddharth and Nasiriany, Soroush and Srirama, Mohan Kumar and Chen, Lawrence Yunliang and Ellis, Kirsty and others},
  journal={arXiv preprint arXiv:2403.12945},
  year={2024}
}

@inproceedings{o2024open,
  title={Open x-embodiment: Robotic learning datasets and rt-x models: Open x-embodiment collaboration 0},
  author={O’Neill, Abby and Rehman, Abdul and Maddukuri, Abhiram and Gupta, Abhishek and Padalkar, Abhishek and Lee, Abraham and Pooley, Acorn and Gupta, Agrim and Mandlekar, Ajay and Jain, Ajinkya and others},
  booktitle={2024 IEEE International Conference on Robotics and Automation (ICRA)},
  pages={6892--6903},
  year={2024},
  organization={IEEE}
}

@article{zhao2023pytorch,
  title={Pytorch fsdp: experiences on scaling fully sharded data parallel},
  author={Zhao, Yanli and Gu, Andrew and Varma, Rohan and Luo, Liang and Huang, Chien-Chin and Xu, Min and Wright, Less and Shojanazeri, Hamid and Ott, Myle and Shleifer, Sam and others},
  journal={arXiv preprint arXiv:2304.11277},
  year={2023}
}

@inproceedings{moritz2018ray,
  title={Ray: A distributed framework for emerging $\{$AI$\}$ applications},
  author={Moritz, Philipp and Nishihara, Robert and Wang, Stephanie and Tumanov, Alexey and Liaw, Richard and Liang, Eric and Elibol, Melih and Yang, Zongheng and Paul, William and Jordan, Michael I and others},
  booktitle={13th USENIX symposium on operating systems design and implementation (OSDI 18)},
  pages={561--577},
  year={2018}
}

@article{liu2023libero,
  title={Libero: Benchmarking knowledge transfer for lifelong robot learning},
  author={Liu, Bo and Zhu, Yifeng and Gao, Chongkai and Feng, Yihao and Liu, Qiang and Zhu, Yuke and Stone, Peter},
  journal={Advances in Neural Information Processing Systems},
  volume={36},
  pages={44776--44791},
  year={2023}
}

@article{chen2025pirl,
  title={$\pi$RL: Online rl fine-tuning for flow-based vision-language-action models},
  author={Chen, Kang and Liu, Zhihao and Zhang, Tonghe and Guo, Zhen and Xu, Si and Lin, Hao and Zang, Hongzhi and Zhang, Quanlu and Yu, Zhaofei and Fan, Guoliang and others},
  journal={arXiv preprint arXiv:2510.25889},
  year={2025}
}

@article{liu2025can,
  title={What can rl bring to vla generalization? an empirical study},
  author={Liu, Jijia and Gao, Feng and Wei, Bingwen and Chen, Xinlei and Liao, Qingmin and Wu, Yi and Yu, Chao and Wang, Yu},
  journal={arXiv preprint arXiv:2505.19789},
  year={2025}
}

@article{lu2025vla,
  title={Vla-rl: Towards masterful and general robotic manipulation with scalable reinforcement learning},
  author={Lu, Guanxing and Guo, Wenkai and Zhang, Chubin and Zhou, Yuheng and Jiang, Haonan and Gao, Zifeng and Tang, Yansong and Wang, Ziwei},
  journal={arXiv preprint arXiv:2505.18719},
  year={2025}
}

@article{li2025simplevla,
  title={Simplevla-rl: Scaling vla training via reinforcement learning},
  author={Li, Haozhan and Zuo, Yuxin and Yu, Jiale and Zhang, Yuhao and Yang, Zhaohui and Zhang, Kaiyan and Zhu, Xuekai and Zhang, Yuchen and Chen, Tianxing and Cui, Ganqu and others},
  journal={arXiv preprint arXiv:2509.09674},
  year={2025}
}

@article{beyer2024paligemma,
  title={Paligemma: A versatile 3b vlm for transfer},
  author={Beyer, Lucas and Steiner, Andreas and Pinto, Andr{\'e} Susano and Kolesnikov, Alexander and Wang, Xiao and Salz, Daniel and Neumann, Maxim and Alabdulmohsin, Ibrahim and Tschannen, Michael and Bugliarello, Emanuele and others},
  journal={arXiv preprint arXiv:2407.07726},
  year={2024}
}

@article{kim2025fine,
  title={Fine-tuning vision-language-action models: Optimizing speed and success},
  author={Kim, Moo Jin and Finn, Chelsea and Liang, Percy},
  journal={arXiv preprint arXiv:2502.19645},
  year={2025}
}

@article{yang2026efficientvla,
  title={Efficientvla: Training-free acceleration and compression for vision-language-action models},
  author={Yang, Yantai and Wang, Yuhao and Wen, Zichen and Zhongwei, Luo and Zou, Chang and Zhang, Zhipeng and Wen, Chuan and Zhang, Linfeng},
  journal={Advances in Neural Information Processing Systems},
  volume={38},
  pages={40891--40914},
  year={2026}
}

@inproceedings{agarwal2024policy,
  title={On-policy distillation of language models: Learning from self-generated mistakes},
  author={Agarwal, Rishabh and Vieillard, Nino and Zhou, Yongchao and Stanczyk, Piotr and Ramos Garea, Sabela and Geist, Matthieu and Bachem, Olivier},
  booktitle={International Conference on Learning Representations},
  volume={2024},
  pages={21246--21263},
  year={2024}
}

@article{li2026rethinking,
  title={Rethinking on-policy distillation of large language models: Phenomenology, mechanism, and recipe},
  author={Li, Yaxuan and Zuo, Yuxin and He, Bingxiang and Zhang, Jinqian and Xiao, Chaojun and Qian, Cheng and Yu, Tianyu and Gao, Huan-ang and Yang, Wenkai and Liu, Zhiyuan and others},
  journal={arXiv preprint arXiv:2604.13016},
  year={2026}
}

@article{li2026video,
  title={Video-opd: Efficient post-training of multimodal large language models for temporal video grounding via on-policy distillation},
  author={Li, Jiaze and Yin, Hao and Xu, Haoran and Xu, Boshen and Tan, Wenhui and He, Zewen and Ju, Jianzhong and Luo, Zhenbo and Luan, Jian},
  journal={arXiv preprint arXiv:2602.02994},
  year={2026}
}

@article{xu2026tip,
  title={Tip: Token importance in on-policy distillation},
  author={Xu, Yuanda and Sang, Hejian and Zhou, Zhengze and He, Ran and Wang, Zhipeng and Geramifard, Alborz},
  journal={arXiv preprint arXiv:2604.14084},
  year={2026}
}

@article{song2026survey,
  title={A survey of on-policy distillation for large language models},
  author={Song, Mingyang and Zheng, Mao},
  journal={arXiv preprint arXiv:2604.00626},
  year={2026}
}

@article{wen2025tinyvla,
  title={TinyVLA: toward fast, data-efficient vision-language-action models for robotic manipulation},
  author={Wen, Junjie and Zhu, Yichen and Li, Jinming and Zhu, Minjie and Tang, Zhibin and Wu, Kun and Xu, Zhiyuan and Liu, Ning and Cheng, Ran and Shen, Chaomin and others},
  journal={IEEE Robotics and Automation Letters},
  volume={10},
  number={4},
  pages={3988--3995},
  year={2025},
  publisher={IEEE}
}

@article{chen2026last,
  title={LaST-R1: Reinforcing Robotic Manipulation via Adaptive Physical Latent Reasoning},
  author={Chen, Hao and Liu, Jiaming and Yan, Zhonghao and Han, Nuowei and Zhang, Renrui and Gu, Chenyang and Gao, Jialin and Guo, Ziyu and Qian, Siyuan and Wang, Yinxi and others},
  journal={arXiv preprint arXiv:2604.28192},
  year={2026}
}

@article{touvron2023llama,
  title={Llama 2: Open foundation and fine-tuned chat models},
  author={Touvron, Hugo and Martin, Louis and Stone, Kevin and Albert, Peter and Almahairi, Amjad and Babaei, Yasmine and Bashlykov, Nikolay and Batra, Soumya and Bhargava, Prajjwal and Bhosale, Shruti and others},
  journal={arXiv preprint arXiv:2307.09288},
  year={2023}
}

@article{black2024pi_0,
  title={$\pi\_0$: A Vision-Language-Action Flow Model for General Robot Control},
  author={Black, Kevin and Brown, Noah and Driess, Danny and Esmail, Adnan and Equi, Michael and Finn, Chelsea and Fusai, Niccolo and Groom, Lachy and Hausman, Karol and Ichter, Brian and others},
  journal={arXiv preprint arXiv:2410.24164},
  year={2024}
}

@article{intelligence2025pi_,
  title={$\pi$\_$0.5$: a Vision-Language-Action Model with Open-World Generalization},
  author={Intelligence, Physical and Black, Kevin and Brown, Noah and Darpinian, James and Dhabalia, Karan and Driess, Danny and Esmail, Adnan and Equi, Michael and Finn, Chelsea and Fusai, Niccolo and others},
  journal={arXiv preprint arXiv:2504.16054},
  year={2025}
}

@article{liu2025hybridvla,
  title={Hybridvla: Collaborative diffusion and autoregression in a unified vision-language-action model},
  author={Liu, Jiaming and Chen, Hao and An, Pengju and Liu, Zhuoyang and Zhang, Renrui and Gu, Chenyang and Li, Xiaoqi and Guo, Ziyu and Chen, Sixiang and Liu, Mengzhen and others},
  journal={arXiv preprint arXiv:2503.10631},
  year={2025}
}

@article{chen2025fast,
  title={Fast-in-slow: A dual-system foundation model unifying fast manipulation within slow reasoning},
  author={Chen, Hao and Liu, Jiaming and Gu, Chenyang and Liu, Zhuoyang and Zhang, Renrui and Li, Xiaoqi and He, Xiao and Guo, Yandong and Fu, Chi-Wing and Zhang, Shanghang and others},
  journal={arXiv preprint arXiv:2506.01953},
  year={2025}
}

@article{liu2026last,
  title={LaST $ \_ $\{$0$\}$ $: Latent Spatio-Temporal Chain-of-Thought for Robotic Vision-Language-Action Model},
  author={Liu, Zhuoyang and Liu, Jiaming and Chen, Hao and Yu, Jiale and Guo, Ziyu and Hou, Chengkai and Gu, Chenyang and Mi, Xiangju and Zhang, Renrui and Wu, Kun and others},
  journal={arXiv preprint arXiv:2601.05248},
  year={2026}
}

@article{karamcheti2024prismatic,
  title={Prismatic vlms: Investigating the design space of visually-conditioned language models},
  author={Karamcheti, Siddharth and Nair, Suraj and Balakrishna, Ashwin and Liang, Percy and Kollar, Thomas and Sadigh, Dorsa},
  journal={arXiv preprint arXiv:2402.07865},
  year={2024}
}

@misc{bai2025qwen3vltechnicalreport,
      title={Qwen3-VL Technical Report}, 
      author={Shuai Bai and Yuxuan Cai and Ruizhe Chen and Keqin Chen and Xionghui Chen and Zesen Cheng and Lianghao Deng and Wei Ding and Chang Gao and Chunjiang Ge and Wenbin Ge and Zhifang Guo and Qidong Huang and Jie Huang and Fei Huang and Binyuan Hui and Shutong Jiang and Zhaohai Li and Mingsheng Li and Mei Li and Kaixin Li and Zicheng Lin and Junyang Lin and Xuejing Liu and Jiawei Liu and Chenglong Liu and Yang Liu and Dayiheng Liu and Shixuan Liu and Dunjie Lu and Ruilin Luo and Chenxu Lv and Rui Men and Lingchen Meng and Xuancheng Ren and Xingzhang Ren and Sibo Song and Yuchong Sun and Jun Tang and Jianhong Tu and Jianqiang Wan and Peng Wang and Pengfei Wang and Qiuyue Wang and Yuxuan Wang and Tianbao Xie and Yiheng Xu and Haiyang Xu and Jin Xu and Zhibo Yang and Mingkun Yang and Jianxin Yang and An Yang and Bowen Yu and Fei Zhang and Hang Zhang and Xi Zhang and Bo Zheng and Humen Zhong and Jingren Zhou and Fan Zhou and Jing Zhou and Yuanzhi Zhu and Ke Zhu},
      year={2025},
      eprint={2511.21631},
      archivePrefix={arXiv},
      primaryClass={cs.CV},
      url={https://arxiv.org/abs/2511.21631}, 
}

@article{chen2025conrft,
  title={Conrft: A reinforced fine-tuning method for vla models via consistency policy},
  author={Chen, Yuhui and Tian, Shuai and Liu, Shugao and Zhou, Yingting and Li, Haoran and Zhao, Dongbin},
  journal={arXiv preprint arXiv:2502.05450},
  year={2025}
}

@article{liu2024rdt,
  title={Rdt-1b: a diffusion foundation model for bimanual manipulation},
  author={Liu, Songming and Wu, Lingxuan and Li, Bangguo and Tan, Hengkai and Chen, Huayu and Wang, Zhengyi and Xu, Ke and Su, Hang and Zhu, Jun},
  journal={arXiv preprint arXiv:2410.07864},
  year={2024}
}

@article{zang2025rlinf,
  title={Rlinf-vla: A unified and efficient framework for vla+ rl training},
  author={Zang, Hongzhi and Wei, Mingjie and Xu, Si and Wu, Yongji and Guo, Zhen and Wang, Yuanqing and Lin, Hao and Shi, Liangzhi and Xie, Yuqing and Xu, Zhexuan and others},
  journal={arXiv preprint arXiv:2510.06710},
  year={2025}
}

@misc{chen2025tgrpofinetuningvisionlanguageactionmodel,
      title={TGRPO :Fine-tuning Vision-Language-Action Model via Trajectory-wise Group Relative Policy Optimization}, 
      author={Zengjue Chen and Runliang Niu and He Kong and Qi Wang and Qianli Xing and Zipei Fan},
      year={2025},
      eprint={2506.08440},
      archivePrefix={arXiv},
      primaryClass={cs.RO},
      url={https://arxiv.org/abs/2506.08440}, 
}

@article{zhong2026vlaopd,
  title={{VLA-OPD}: Bridging Offline {SFT} and Online {RL} for Vision-Language-Action Models via On-Policy Distillation},
  author={Zhong, Zhide and Yan, Haodong and Li, Junfeng and He, Junjie and Zhang, Tianran and Li, Haoang},
  journal={arXiv preprint arXiv:2603.26666},
  year={2026},
  url={https://arxiv.org/abs/2603.26666}
}

@article{guo2026papovla,
  title={{PAPO-VLA}: Planning-Aware Policy Optimization for Vision-Language-Action Models},
  author={Guo, Peizheng and Wang, Jingyao and Zheng, Changwen and Qiang, Wenwen},
  journal={arXiv preprint arXiv:2605.19580},
  year={2026},
  url={https://arxiv.org/abs/2605.19580}
}

@article{shukor2025smolvla,
  title={Smolvla: A vision-language-action model for affordable and efficient robotics},
  author={Shukor, Mustafa and Aubakirova, Dana and Capuano, Francesco and Kooijmans, Pepijn and Palma, Steven and Zouitine, Adil and Aractingi, Michel and Pascal, Caroline and Russi, Martino and Marafioti, Andres and others},
  journal={arXiv preprint arXiv:2506.01844},
  year={2025}
}

@inproceedings{zhang2025reinflow,
  title={ReinFlow: Fine-tuning Flow Matching Policy with Online Reinforcement Learning},
  author={Zhang, Tonghe and Yu, Chao and Su, Sichang and Wang, Yu},
  booktitle={Advances in Neural Information Processing Systems},
  year={2025},
  url={https://proceedings.neurips.cc/paper_files/paper/2025/file/98d6f928497d9eaad9f320fb2db3040d-Paper-Conference.pdf}
}

@article{xu2026rltoken,
  title={RL Token: Bootstrapping Online RL with Vision-Language-Action Models},
  author={Xu, Charles and Springenberg, Jost Tobias and Equi, Michael and Amin, Ali and Esmail, Adnan and Levine, Sergey and Ke, Liyiming},
  journal={arXiv preprint arXiv:2604.23073},
  year={2026},
  url={https://arxiv.org/abs/2604.23073}
}

@article{xiao2025pld,
  title={Self-Improving Vision-Language-Action Models with Data Generation via Residual RL},
  author={Xiao, Wenli and Lin, Haotian and Peng, Andy and Xue, Haoru and He, Tairan and Xie, Yuqi and Hu, Fengyuan and Wu, Jimmy and Luo, Zhengyi and Fan, Linxi "Jim" and Shi, Guanya and Zhu, Yuke},
  journal={arXiv preprint arXiv:2511.00091},
  year={2025},
  url={https://arxiv.org/abs/2511.00091}
}

@article{lei2025rl,
  title={Rl-100: Performant robotic manipulation with real-world reinforcement learning},
  author={Lei, Kun and Li, Huanyu and Yu, Dongjie and Wei, Zhenyu and Guo, Lingxiao and Jiang, Zhennan and Wang, Ziyu and Liang, Shiyu and Xu, Huazhe},
  journal={arXiv preprint arXiv:2510.14830},
  year={2025}
}

@book{sutton2018rl,
  title={Reinforcement Learning: An Introduction},
  author={Sutton, Richard S. and Barto, Andrew G.},
  edition={Second},
  publisher={The MIT Press},
  year={2018},
  url={https://mitpress.mit.edu/9780262039246/reinforcement-learning/}
}

@inproceedings{gu2024minillm,
  title={{MiniLLM}: Knowledge Distillation of Large Language Models},
  author={Gu, Yuxian and Dong, Li and Wei, Furu and Huang, Minlie},
  booktitle={International Conference on Learning Representations},
  year={2024},
  url={https://openreview.net/forum?id=5h0qf7IBZZ}
}

@inproceedings{wu2026policy,
  title={On-policy Reinforcement Fine-tuning with Offline reward for Multi-step Embodied Planning},
  author={Wu, Di and Fan, Jiaxin and Gu, Chloe and Wang, Guanbo and Yin, Wei and Li, Wenhao and Jin, Bo},
  booktitle={Proceedings of the 64th Annual Meeting of the Association for Computational Linguistics (Volume 1: Long Papers)},
  pages={39277--39307},
  year={2026}
}

@article{julg2025rpd,
  title={Refined Policy Distillation: From VLA Generalists to RL Experts},
  author={J{\"u}lg, Tobias and Burgard, Wolfram and Walter, Florian},
  journal={arXiv preprint arXiv:2503.05833},
  year={2025},
  url={https://arxiv.org/abs/2503.05833}
}
}

\clearpage
\onecolumn
\setcounter{figure}{0}
\setcounter{table}{0}
\setcounter{equation}{0}
\renewcommand{\thefigure}{S\arabic{figure}}
\renewcommand{\thetable}{S\arabic{table}}
\renewcommand{\theequation}{S\arabic{equation}}
\renewcommand{\theHfigure}{S\arabic{figure}}
\renewcommand{\theHtable}{S\arabic{table}}
\renewcommand{\theHequation}{S\arabic{equation}}
\phantomsection
\pdfbookmark[0]{Appendix}{appendix}
\begingroup
\centering
\Large
\textbf{\thetitle}\\
\vspace{0.5em}Appendix \\
\vspace{1.0em}
\par
\endgroup

\begingroup
\hypersetup{linktoc=all}
\setcounter{tocdepth}{2}
\section*{Contents}
\makeatletter
\let\supplementarycontentsline\contentsline
\renewcommand{\contentsline}[4]{\def\supplementaryentry{#2}\patchcmd{\supplementaryentry}{\hskip -1em.~}{}{}{}\patchcmd{\supplementaryentry}{\hskip -1em.\nobreakspace {}}{}{}{}\supplementarycontentsline{#1}{\supplementaryentry}{#3}{#4}}
\renewcommand{\numberline}[1]{\hb@xt@\@tempdima{#1.\hfil}}
\patchcmd{\l@section}{1.5em}{2.2em}{}{}
\renewcommand{\l@subsection}{\@dottedtocline{2}{2.2em}{3em}}
\@starttoc{apxtoc}
\makeatother
\endgroup
\clearpage

\let\supplementaryaddtocontents\addtocontents
\renewcommand{\addtocontents}[2]{\ifstrequal{#1}{toc}
    {\supplementaryaddtocontents{apxtoc}{#2}}
    {\supplementaryaddtocontents{#1}{#2}}}

\appendix

\section{Policy Model Details}
\label{sec:policy_model_details}

\begin{figure}[t]
\centering
\includegraphics[width=\linewidth]{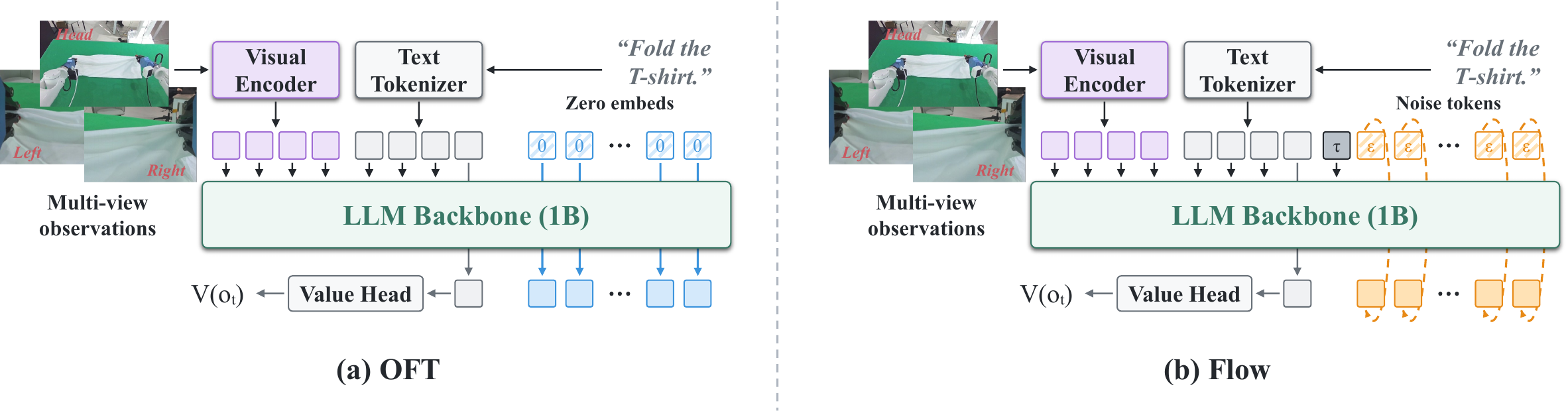}
\caption{\textbf{Policy Architectures of ReOPD-OFT and ReOPD-Flow.} Each policy encodes the observation and instruction with its LLM backbone, and the value head reads the final prompt token. (a) Zero-embedded placeholders are decoded in a single pass into bin logits. (b) A flow-timestep token and noisy action tokens are mapped to velocities, which are integrated over $K$ denoising steps ($K=5$ by default).}
\label{fig:appd_arch}
\end{figure}

The ReOPD-OFT and ReOPD-Flow policies use a Qwen3-VL-based architecture~\cite{bai2025qwen3vltechnicalreport} comprising a SigLIP2-based vision encoder~\cite{tschannen2025siglip} and an LLM backbone, with different action input and output modules.
\cref{fig:appd_arch} illustrates the two architectures, which are shared by the teacher and the student policies.
The 4B teacher policy uses all 36 decoder layers of the backbone, and the 1B student policy is obtained by pruning the pre-trained 4B model, keeping its vision encoder, embedding table, and output head but only the first 9 decoder layers.
Within each instantiation, the teacher and student use the same action representation, allowing the teacher to score student-sampled outputs directly.
On LIBERO and RoboTwin 2.0, the policy observes a single third-person RGB image at a resolution of $256\times256$ together with the language instruction and uses no proprioceptive state, whereas the real-world policy observes RGB images from three camera views at the same resolution.
Both policies use a four-layer MLP value head that maps the hidden state of the final prompt token to the state-value estimate $V(\mathbf{s}_t)$.

\suppressfloats[t]

\subsection{ReOPD-OFT Policy Details}
\label{sec:policy_model_parallel_discrete_actions}

Every action coordinate is normalized to $[-1,1]$ with statistics of the training demonstrations and discretized into $B=256$ uniform bins.
We append $J=H\times d_a$ zero-embedded action placeholders to the multimodal prompt, where $H$ is the chunk length and $d_a$ is the dimension of each action.
The placeholders are ordered by action step, with the $d_a$ coordinates of each action grouped together.
At each position, the output head yields the bin logits $\mathbf{z}_{\theta,j}\in\mathbb{R}^{B}$, whose softmax defines a categorical distribution over the $B$ bins.
At inference, the policy uses \texttt{argmax} decoding at every position.
Each selected bin is decoded to its center and de-normalized to the control space.
The resulting gripper commands lie in $[0,1]$ and are binarized at a threshold of 0.5.
The decoded chunk is executed in an open-loop manner for $H$ environment steps before the policy makes its next decision from the newly received observation.

\subsection{ReOPD-Flow Policy Details}
\label{sec:policy_model_flow_matching_continuous_actions}

We use $K=5$ denoising steps by default, with a uniform flow-time grid $u_k=1-k/K$ for $k=0,\ldots,K$.
The process starts from Gaussian noise $\mathbf{X}_{t,0}$ at $u_0=1$ and ends with the action chunk $\mathbf{X}_{t,K}$ at $u_K=0$.
For supervised pre-training and fine-tuning, we use conditional flow matching on the linear path $\mathbf{X}_t^{u}=u\boldsymbol{\varepsilon}+(1-u)\mathbf{a}_t$, where actions are represented in normalized coordinates and $\boldsymbol{\varepsilon}\sim\mathcal{N}(\mathbf{0},\mathbf{I})$; the target velocity is $\boldsymbol{\varepsilon}-\mathbf{a}_t$.
At each denoising step, a flow-timestep token encoding $u_k$ and $H$ action tokens, each encoding one row of the noisy chunk $\mathbf{X}_{t,k}$ with a two-layer MLP, are appended to the prompt.
Thus, $J=H$ counts only the action tokens, excluding the flow-timestep token.
The output hidden states of the action tokens are decoded into the predicted velocity $\mathbf{v}_\theta(c_{t,k})\in\mathbb{R}^{H\times d_a}$, where $c_{t,k}=(\mathbf{s}_t,k,\mathbf{X}_{t,k})$ is the denoising context.
At inference, the policy applies the deterministic Euler update $\mathbf{X}_{t,k+1}=\mathbf{X}_{t,k}-\mathbf{v}_\theta(c_{t,k})/K$ for $k=0,\ldots,K-1$.
The resulting chunk $\mathbf{X}_{t,K}$ is de-normalized and executed in an open-loop manner for $H$ environment steps before the next decision.
The stochastic transitions used during ReOPD rollout collection are described in \cref{sec:instantiation_flow_matching_continuous_actions}.

\subsection{Attention Masks}
\label{sec:attention_masks}

\begin{figure}[t]
\centering
\includegraphics[width=\linewidth]{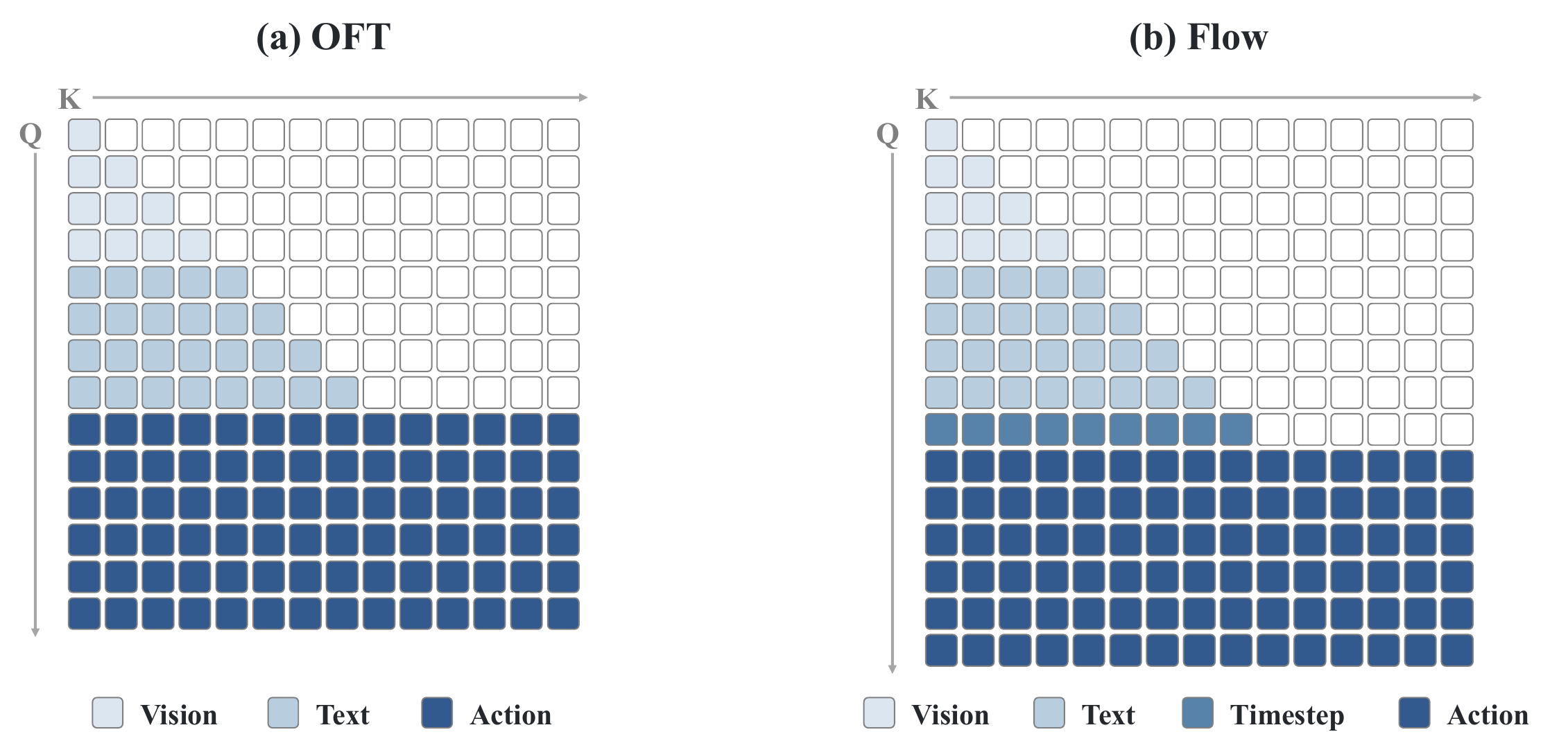}
\caption{\textbf{Attention Masks of the ReOPD-OFT and ReOPD-Flow Policies.} Rows are queries (Q), columns are keys (K), and colors mark the query token type. The prompt keeps the causal mask, while action tokens attend to the whole prompt, to each other, and in (b) to the flow-timestep token.}
\label{fig:appd_mask}
\end{figure}

\cref{fig:appd_mask} compares the attention masks of the ReOPD-OFT and ReOPD-Flow policies.
In both cases, the multimodal prompt retains the LLM's causal mask and does not attend to any appended tokens, so the value estimate depends only on the visual observations and language instruction.
In the ReOPD-OFT policy, each placeholder attends to the entire prompt and bidirectionally to all other placeholders, so that all $J$ positions are decoded jointly in one forward pass.
In the ReOPD-Flow policy, the flow-timestep token attends to the prompt and itself, while the action tokens attend to the prompt, the flow-timestep token, and all other action tokens.
As a result, the action tokens exchange information within the chunk at every denoising step, so the predicted velocity of each row depends on the entire noisy chunk.
The ReOPD-Flow policy encodes the prompt once per decision and caches its layer-wise keys and values.
Each denoising step then processes only the $1+H$ suffix tokens, which attend to the cached prompt features and the permitted suffix positions.

\section{Instantiation Details of ReOPD}
\label{sec:instantiation_details_of_reopd}

This section provides step-by-step implementation details for ReOPD-OFT and ReOPD-Flow, the two instantiations introduced in Sec.~\ref{sec:instantiation} of the main paper.
\cref{alg:appd_oft,alg:appd_flow} summarize their respective training procedures.

\subsection{ReOPD-OFT}
\label{sec:instantiation_parallel_discrete_actions}

\noindent\textbf{1. Collect Student Rollouts.}
At the start of iteration $n$, we freeze a copy of the student as $\pi_{\theta_{\mathrm{old}}}$ and use it to interact with the environment.
At decision $t$, the policy samples each action token $a_{t,j}$ from its categorical distribution $p_{\theta_{\mathrm{old}},j}(\cdot\mid\mathbf{s}_t)$, for $j=1,\ldots,J$ with $J=H\times d_a$.
The tokens are decoded into an $H$-step action chunk for execution.
We store the context $\mathbf{s}_t$, sampled tokens, their rollout log-probabilities, and the value estimate $V(\mathbf{s}_t)$.
An episode ending at decision $T$ receives $r_T=1$ on success and $r_T=0$ otherwise, including timeouts; all earlier rewards are zero.

\noindent\textbf{2. Compute Environmental Advantages.}
GAE~\cite{schulman2015high} combines the terminal reward and stored values to estimate the advantage of each decision, using $\gamma=0.99$ and $\lambda=0.95$.
Adding each unstandardized advantage to its stored value gives the value-regression target $R_t$.
We standardize the advantages over all valid decisions in the rollout batch to obtain $\hat{A}_t^{\mathrm{RL}}$, and assign this same environmental credit to all $J$ tokens of the chunk.
For a batch with no successful episode, we set $\hat{A}_t^{\mathrm{RL}}=0$ for every decision.

\noindent\textbf{3. Compute Teacher Credits.}
The fixed teacher evaluates the same sampled tokens under the same contexts, giving probabilities $q_j(a_{t,j}\mid\mathbf{s}_t)$.
The OPD credit compares the teacher and rollout-student probabilities:
\begin{equation}
\hat{A}_{t,j}^{\mathrm{OPD}}
=\log q_j(a_{t,j}\mid\mathbf{s}_t)
-\log p_{\theta_{\mathrm{old}},j}(a_{t,j}\mid\mathbf{s}_t).
\label{eq:appd_oft_credit}
\end{equation}
A positive credit means that the teacher assigns higher probability to the sampled token than the rollout student does.
We divide these credits by their uncentered root mean square $r_n$ over the valid token positions $\mathcal{M}_n$ in the batch, yielding $\tilde{A}_{t,j}^{\mathrm{OPD}}=\hat{A}_{t,j}^{\mathrm{OPD}}/r_n$.
This makes their scale comparable to the environmental advantages while preserving the signs used in the next step.

\noindent\textbf{4. Fuse the Two Credits.}
At every token position, we weight the teacher credit by $\alpha_n$ and the environmental advantage by $1-\alpha_n$.
The signal with the larger weight leads, with ties assigned to the environment.
Let $u_{t,j}$ be the weighted leader credit and $v_{t,j}$ the weighted follower credit.
We keep the leader and add the follower only when their signs agree:
\begin{equation}
\hat{A}_{t,j}^{\mathrm{ReOPD}}
=u_{t,j}+\mathbf{1}[u_{t,j}v_{t,j}>0]v_{t,j}.
\label{eq:appd_fusion}
\end{equation}
Thus, the follower can strengthen the leader's update direction but cannot reverse it.
To shift priority from the teacher to the environment, $\alpha_n$ decreases from 1 to 0 over a schedule of $N$ iterations:
\begin{equation}
\omega_n=\frac{(1-\phi)n}{\phi(N-1)+(1-2\phi)n},\qquad
\alpha_n=\frac{1}{2}
\left[1-\frac{\tanh\!\big(\kappa(\omega_n-\tfrac{1}{2})\big)}
{\tanh(\kappa/2)}\right],\quad 0\le n<N.
\label{eq:appd_schedule}
\end{equation}
The parameter $\kappa$ controls the transition sharpness.
We use $\kappa=6$ and $\phi=1/4$: the two weights intersect at $n/(N-1)=\phi$, when leadership passes to the environment.
If training continues beyond this schedule, $\alpha_n$ remains zero.

\begin{algorithm}[b]
\caption{ReOPD-OFT}
\label{alg:appd_oft}
\begin{algorithmic}[1]
\Require Student policy $\pi_\theta$ with value head $V_\theta$, fixed teacher policy $\pi_{\mathrm{tea}}$, training budget, schedule horizon $N$, schedule $(\kappa,\phi)$
\Ensure Trained student $\pi_\theta$
\For{each training iteration $n$ within the training budget}
    \Statex \hspace{\algorithmicindent}\textit{// 1. Collect student rollouts}
    \State $\theta_{\mathrm{old}}\gets\theta$
    \For{each decision step $t$ of the parallel episodes}
        \State Run one forward pass on $\mathbf{s}_t$ and $J=H\times d_a$ placeholders to obtain $\mathbf{z}_{\theta_{\mathrm{old}},j}(\mathbf{s}_t)$ and $V(\mathbf{s}_t)$
        \State Sample $a_{t,j}\sim p_{\theta_{\mathrm{old}},j}(\cdot\mid\mathbf{s}_t)$ for $j=1,\ldots,J$
        \State Store $\mathbf{s}_t$, $a_{t,1:J}$, $\log p_{\theta_{\mathrm{old}},j}(a_{t,j}\mid\mathbf{s}_t)$, and $V(\mathbf{s}_t)$
        \State Decode $a_{t,1:J}$ to bin centers, de-normalize, and execute the $H$ actions
    \EndFor
    \Statex \hspace{\algorithmicindent}\textit{// 2. Compute environmental advantages}
    \State Assign terminal reward $r_T=1$ on success and $r_T=0$ otherwise; set all intermediate rewards to zero
    \State Use GAE to compute $R_t$ and batch-standardized $\hat{A}^{\mathrm{RL}}_t$; set $\hat{A}^{\mathrm{RL}}_t=0$ if no episode succeeds
    \Statex \hspace{\algorithmicindent}\textit{// 3. Compute teacher credits}
    \State Query the teacher on the stored contexts to obtain $\log q_j(a_{t,j}\mid\mathbf{s}_t)$
    \State $\hat{A}^{\mathrm{OPD}}_{t,j}\gets\log q_j(a_{t,j}\mid\mathbf{s}_t)-\log p_{\theta_{\mathrm{old}},j}(a_{t,j}\mid\mathbf{s}_t)$
    \State Compute $r_n$ over $\mathcal{M}_n$ and set $\tilde{A}^{\mathrm{OPD}}_{t,j}\gets\hat{A}^{\mathrm{OPD}}_{t,j}/r_n$
    \Statex \hspace{\algorithmicindent}\textit{// 4. Fuse the two credits}
    \State Compute $\alpha_n$ with \cref{eq:appd_schedule} for $n<N$; otherwise set $\alpha_n=0$
    \State $(u_{t,j},v_{t,j})\gets\big(\alpha_n\tilde{A}^{\mathrm{OPD}}_{t,j},(1-\alpha_n)\hat{A}^{\mathrm{RL}}_t\big)$ if $\alpha_n>\frac{1}{2}$, and the swapped pair otherwise \Comment{leader $u$, follower $v$}
    \State $\hat{A}^{\mathrm{ReOPD}}_{t,j}\gets u_{t,j}+\mathbf{1}[u_{t,j}v_{t,j}>0]\,v_{t,j}$
    \Statex \hspace{\algorithmicindent}\textit{// 5. Update the student and value head}
    \For{each mini-batch in a single pass over the stored rollouts}
        \State Recompute $\log p_{\theta,j}(a_{t,j}\mid\mathbf{s}_t)$ and $V_\theta(\mathbf{s}_t)$ on the stored prompts
        \State $\log\rho_{t,j}\gets\log p_{\theta,j}(a_{t,j}\mid\mathbf{s}_t)-\log p_{\theta_{\mathrm{old}},j}(a_{t,j}\mid\mathbf{s}_t)$; form $\rho_t^{(j)}$
        \State Take a gradient step on $-\mathcal{J}_{\mathrm{ReOPD}}(\theta)+c_V\mathcal{L}_V(\theta)$
    \EndFor
\EndFor
\end{algorithmic}
\end{algorithm}

\noindent\textbf{5. Update the Student and Value Head.}
The current student recomputes the probabilities $p_{\theta,j}$ of the stored tokens.
At each position, the probability ratio is $\rho_{t,j}(\theta)=p_{\theta,j}(a_{t,j}\mid\mathbf{s}_t)/p_{\theta_{\mathrm{old}},j}(a_{t,j}\mid\mathbf{s}_t)$, and the joint chunk ratio is $\rho_t(\theta)=\prod_{j=1}^{J}\rho_{t,j}(\theta)$.
To apply each credit to its own token while clipping with the joint ratio, we use $\rho_t^{(j)}(\theta)=\rho_{t,j}(\theta)\operatorname{sg}[\rho_t(\theta)/\rho_{t,j}(\theta)]$, where $\operatorname{sg}$ stops the gradient.
Its numerical value equals $\rho_t$, but its gradient passes only through position $j$.
The student maximizes
\begin{equation}
\begin{aligned}
\mathcal{J}_{\mathrm{ReOPD}}(\theta)
&=\hat{\mathbb{E}}_t\!\left[
\sum_{j=1}^{J}\ell_{\mathrm{policy}}\!\left(
\rho_t^{(j)}(\theta),\hat{A}_{t,j}^{\mathrm{ReOPD}}
\right)\right],\\
\ell_{\mathrm{policy}}(\rho,A)
&=\min\!\left\{\rho A,\,
\operatorname{clip}(\rho,1-\epsilon_-,1+\epsilon_+)A\right\},
\end{aligned}
\label{eq:appd_objective}
\end{equation}
where $\hat{\mathbb{E}}_t$ averages over valid decisions, $\epsilon_-=0.2$, and $\epsilon_+=0.28$.
Each token's clipping branch depends on its own fused advantage and the shared chunk ratio.
The value head regresses $R_t$ using the clipped value loss $\mathcal{L}_V$~\cite{schulman2017proximal}, with clipping radius $\epsilon_V=0.2$ around the stored value.
We minimize $-\mathcal{J}_{\mathrm{ReOPD}}+c_V\mathcal{L}_V$ with $c_V=1$ in a single pass over the rollout mini-batches, keeping the stored samples, rollout probabilities, credits, and regression targets fixed.
No entropy bonus or reference-policy KL penalty is added.

\subsection{ReOPD-Flow}
\label{sec:instantiation_flow_matching_continuous_actions}

\noindent\textbf{1. Collect Student Rollouts.}
At iteration $n$, the frozen rollout student $\pi_{\theta_{\mathrm{old}}}$ generates each chunk from Gaussian noise through $K$ denoising steps ($K=5$ by default), with $J=H$ action tokens.
To obtain likelihoods for policy updates, we uniformly select two distinct steps $\mathcal{K}_t\subset\{0,\ldots,K-1\}$ at each decision and replace their deterministic updates with Gaussian transitions, following $\pi_{\mathrm{RL}}$~\cite{chen2025pirl}.
At a selected step, we sample $\mathbf{X}_{t,k+1}\sim\mathcal{N}(\boldsymbol{\mu}_{\theta_{\mathrm{old}}}(c_{t,k}),\sigma_k^2\mathbf{I})$, where $c_{t,k}=(\mathbf{s}_t,k,\mathbf{X}_{t,k})$.
For a policy with parameters $\theta$, the transition mean and noise scale are
\begin{equation}
\begin{aligned}
\boldsymbol{\mu}_\theta(c_{t,k})
&=\mathbf{X}_{t,k}-\Delta\mathbf{v}_\theta(c_{t,k})
-\frac{\sigma_k^2}{2u_k}\left[\mathbf{X}_{t,k}+(1-u_k)\mathbf{v}_\theta(c_{t,k})\right],\\
\sigma_k&=\eta\sqrt{\frac{\Delta\,u_k}{1-u_{\max(k,1)}}},
\qquad u_k=1-k/K,\quad\Delta=1/K,\quad\eta=0.5.
\end{aligned}
\label{eq:appd_sde}
\end{equation}
The first two terms give the Euler update; the final term is the SDE drift correction accompanying the added noise.
The denominator uses $u_1$ at $k=0$ to avoid division by zero.
All unselected steps use deterministic Euler updates.
We execute the final chunk after de-normalization and store the context and value of each decision, together with each selected transition and its rollout log-densities.
The episode receives the same terminal success reward as ReOPD-OFT; evaluation uses deterministic denoising at all steps.

\noindent\textbf{2. Compute Environmental Advantages.}
As in ReOPD-OFT, GAE provides the advantages and value targets $R_t$; the advantages are then standardized over the rollout batch to obtain $\hat{A}_t^{\mathrm{RL}}$.
The environmental advantage is computed once per executed chunk and shared across all its selected transitions and action-token positions.
The same zero-advantage rule applies when the batch contains no successful episode.

\noindent\textbf{3. Compute Teacher Credits.}
The teacher evaluates each stored transition under the same context $c_{t,k}$, using its velocity prediction in \cref{eq:appd_sde} to obtain $\boldsymbol{\mu}_{\mathrm{tea}}$.
The teacher and both student policies use the same covariance $\sigma_k^2\mathbf{I}$.
For the sampled row $\mathbf{x}_{t,k+1,j}$, the teacher-minus-rollout log-density therefore becomes
\begin{equation}
\hat{A}_{t,k,j}^{\mathrm{OPD}}
=\frac{\|\mathbf{x}_{t,k+1,j}-\boldsymbol{\mu}_{\theta_{\mathrm{old}},j}\|^2
-\|\mathbf{x}_{t,k+1,j}-\boldsymbol{\mu}_{\mathrm{tea},j}\|^2}{2\sigma_k^2}.
\label{eq:appd_flow_credit}
\end{equation}
Here, each mean is evaluated at the stored context, and subscript $j$ selects its row.
The credit is positive when the sampled row is closer to the teacher mean than to the rollout-student mean.
We normalize these credits by their batch RMS $r_n$, with $\mathcal{M}_n$ now covering all valid $(t,k,j)$ positions, to obtain $\tilde{A}_{t,k,j}^{\mathrm{OPD}}$.

\noindent\textbf{4. Fuse the Two Credits.}
For each selected transition and position, we combine $\tilde{A}_{t,k,j}^{\mathrm{OPD}}$ with the chunk's environmental advantage $\hat{A}_t^{\mathrm{RL}}$ using \cref{eq:appd_fusion,eq:appd_schedule}.
The credit with the larger weight leads, and the other contributes only when their signs agree, yielding $\hat{A}_{t,k,j}^{\mathrm{ReOPD}}$.
Each transition thus receives its own teacher guidance while sharing the feedback from the executed chunk.

\noindent\textbf{5. Update the Student and Value Head.}
The current student recomputes $\boldsymbol{\mu}_\theta$ at each stored context.
Its joint likelihood ratio across all $J$ rows of that transition is
\begin{equation}
\rho_{t,k}(\theta)
=\exp\!\left(
\frac{\|\mathbf{X}_{t,k+1}-\boldsymbol{\mu}_{\theta_{\mathrm{old}}}\|_{\mathrm{F}}^2
-\|\mathbf{X}_{t,k+1}-\boldsymbol{\mu}_\theta\|_{\mathrm{F}}^2}{2\sigma_k^2}
\right),
\label{eq:appd_flow_ratio}
\end{equation}
where $\|\cdot\|_{\mathrm{F}}$ is the Frobenius norm.
The per-row factor $\rho_{t,k,j}$ is the ratio of the current and rollout Gaussian densities of $\mathbf{x}_{t,k+1,j}$.
As in ReOPD-OFT, $\rho_{t,k}^{(j)}=\rho_{t,k,j}\operatorname{sg}[\rho_{t,k}/\rho_{t,k,j}]$ applies each fused credit to its own position under the joint ratio.
We apply \cref{eq:appd_objective} to each selected transition and average over them:
\begin{equation}
\mathcal{J}^{\mathrm{Flow}}_{\mathrm{ReOPD}}(\theta)
=\hat{\mathbb{E}}_t\!\left[
\frac{1}{|\mathcal{K}_t|}\sum_{k\in\mathcal{K}_t}\sum_{j=1}^{J}
\ell_{\mathrm{policy}}\!\left(\rho_{t,k}^{(j)}(\theta),\hat{A}_{t,k,j}^{\mathrm{ReOPD}}\right)
\right].
\label{eq:appd_flow_objective}
\end{equation}
This ratio scores a stored denoising transition conditioned on its input; it is not the marginal likelihood ratio of the final action chunk.
The value loss and optimization procedure are the same as in ReOPD-OFT, with all stored transitions, rollout densities, credits, and value targets held fixed.

\begin{algorithm}[H]
\caption{ReOPD-Flow}
\label{alg:appd_flow}
\begin{algorithmic}[1]
\Require Student policy $\pi_\theta$ with value head $V_\theta$, fixed teacher policy $\pi_{\mathrm{tea}}$, training budget, schedule horizon $N$, schedule $(\kappa,\phi)$, denoising steps $K=5$, noise level $\eta=0.5$
\Ensure Trained student $\pi_\theta$
\For{each training iteration $n$ within the training budget}
    \Statex \hspace{\algorithmicindent}\textit{// 1. Collect student rollouts}
    \State $\theta_{\mathrm{old}}\gets\theta$
    \For{each decision step $t$ of the parallel episodes}
        \State Encode and cache the prompt of $\mathbf{s}_t$; obtain $V(\mathbf{s}_t)$
        \State Store $\mathbf{s}_t$ and $V(\mathbf{s}_t)$
        \State Draw $\mathcal{K}_t\subset\{0,\ldots,K-1\}$ with $|\mathcal{K}_t|=2$ uniformly; sample $\mathbf{X}_{t,0}\sim\mathcal{N}(\mathbf{0},\mathbf{I})$
        \For{$k=0,\ldots,K-1$}
            \State Predict $\mathbf{v}_{\theta_{\mathrm{old}}}(c_{t,k})$ from the suffix pass with $c_{t,k}=(\mathbf{s}_t,k,\mathbf{X}_{t,k})$
            \If{$k\in\mathcal{K}_t$}
                \State Sample $\mathbf{X}_{t,k+1}\sim\mathcal{N}\big(\boldsymbol{\mu}_{\theta_{\mathrm{old}}}(c_{t,k}),\sigma_k^2\mathbf{I}\big)$ using \cref{eq:appd_sde}
                \State Store $(k,\mathbf{X}_{t,k},\mathbf{X}_{t,k+1})$ and the rollout log-density of each sampled row
            \Else
                \State $\mathbf{X}_{t,k+1}\gets\mathbf{X}_{t,k}-\mathbf{v}_{\theta_{\mathrm{old}}}(c_{t,k})/K$
            \EndIf
        \EndFor
        \State De-normalize $\mathbf{X}_{t,K}$ and execute the $H$ actions
    \EndFor
    \Statex \hspace{\algorithmicindent}\textit{// 2. Compute environmental advantages}
    \State Assign terminal reward $r_T=1$ on success and $r_T=0$ otherwise; set all intermediate rewards to zero
    \State Use GAE to compute $R_t$ and batch-standardized $\hat{A}^{\mathrm{RL}}_t$; set $\hat{A}^{\mathrm{RL}}_t=0$ if no episode succeeds
    \Statex \hspace{\algorithmicindent}\textit{// 3. Compute teacher credits}
    \State Replay each stored transition with the teacher to obtain $\boldsymbol{\mu}_{\mathrm{tea}}(c_{t,k})$
    \State Compute $\hat{A}^{\mathrm{OPD}}_{t,k,j}$ for $k\in\mathcal{K}_t$ and $j=1,\ldots,H$
    \State Compute $r_n$ over $\mathcal{M}_n$ and set $\tilde{A}^{\mathrm{OPD}}_{t,k,j}\gets\hat{A}^{\mathrm{OPD}}_{t,k,j}/r_n$
    \Statex \hspace{\algorithmicindent}\textit{// 4. Fuse the two credits}
    \State Compute $\alpha_n$ with \cref{eq:appd_schedule} for $n<N$; otherwise set $\alpha_n=0$
    \State $(u_{t,k,j},v_{t,k,j})\gets\big(\alpha_n\tilde{A}^{\mathrm{OPD}}_{t,k,j},(1-\alpha_n)\hat{A}^{\mathrm{RL}}_t\big)$ if $\alpha_n>\frac{1}{2}$, and the swapped pair otherwise \Comment{leader $u$, follower $v$}
    \State $\hat{A}^{\mathrm{ReOPD}}_{t,k,j}\gets u_{t,k,j}+\mathbf{1}[u_{t,k,j}v_{t,k,j}>0]\,v_{t,k,j}$
    \Statex \hspace{\algorithmicindent}\textit{// 5. Update the student and value head}
    \For{each mini-batch in a single pass over the stored rollouts}
        \State Recompute $\boldsymbol{\mu}_\theta(c_{t,k})$ at the stored contexts and $V_\theta(\mathbf{s}_t)$ from the prompt pass
        \State Compute $\rho_{t,k}$ with \cref{eq:appd_flow_ratio} and form $\rho_{t,k}^{(j)}$
        \State Take a gradient step on $-\mathcal{J}^{\mathrm{Flow}}_{\mathrm{ReOPD}}(\theta)+c_V\mathcal{L}_V(\theta)$
    \EndFor
\EndFor
\end{algorithmic}
\end{algorithm}

\section{Dataset Details}
\label{sec:dataset_details}

\subsection{Pre-Training Data and Student Initialization}
\label{sec:large_scale_pre_training_datasets}

\noindent\textbf{Dataset Composition.}
Our pre-training corpus contains approximately 400K trajectories and 28M frames curated from Open X-Embodiment~\cite{o2024open}, DROID~\cite{khazatsky2024droid}, and RoboMIND~\cite{wu2024robomind}, spanning diverse robots, scenes, objects, and control frequencies.
We follow the data-quality filtering of prior VLA works~\cite{chen2026last,liu2026last} and additionally check robot-state annotations for accuracy and physical consistency.
Each training sample consists of the visual observations at one timestep, the language instruction, and the corresponding action chunk.
\cref{tab:appd_pretrain} lists the dataset sampling ratios; BridgeV2, Kuka, and Fractal together account for more than half of the mixture.

\begin{table}[h]
\centering
\small
\renewcommand{\arraystretch}{1.1}
\setlength{\tabcolsep}{4pt}
\caption{\textbf{Pre-Training Dataset Mixture.} Dataset sampling ratios (\%) used to pre-train both 4B teacher policies.}
\label{tab:appd_pretrain}
\begin{tabular}{lc|lc}
\toprule
\textbf{Dataset} & \textbf{Ratio (\%)} & \textbf{Dataset} & \textbf{Ratio (\%)} \\
\midrule
BridgeV2~\cite{ebert2022bridge,walke2023bridgedata} & 20.82 & NYU Franka Play~\cite{cui2022play} & 0.24 \\
Kuka~\cite{kalashnikov2018qt} & 20.22 & Stanford Hydra~\cite{belkhale2023hydra} & 0.20 \\
Fractal~\cite{rt12022arxiv} & 13.67 & RoboMIND~\cite{wu2024robomind} & 0.20 \\
RoboNet~\cite{dasari2020robonet} & 11.53 & Jaco Play~\cite{dass2023jacoplay} & 0.19 \\
Language Table~\cite{lynch2023interactive} & 7.72 & Dobb-E~\cite{shafiullah2023dobbe} & 0.18 \\
BC-Z~\cite{jang2022bc} & 7.54 & TOTO~\cite{zhou2023train} & 0.17 \\
ManiSkill~\cite{gu2023maniskill2unifiedbenchmarkgeneralizable} & 5.26 & Furniture Bench~\cite{heo2023furniturebench} & 0.09 \\
DROID~\cite{khazatsky2024droid} & 4.82 & UTokyo PR2 Tabletop~\cite{oh2023pr2utokyodatasets} & 0.04 \\
RoboSet~\cite{kumar2023robohive} & 3.21 & UTokyo xArm PickPlace~\cite{matsushima2023weblab} & 0.04 \\
FMB~\cite{luo2023fmb} & 1.50 & CMU Stretch~\cite{mendonca2023structured} & 0.02 \\
TACO Play~\cite{rosetebeas2022latent,mees2023grounding} & 1.26 & DLR SARA Grid Clamp~\cite{padalkar2023guided} & 0.02 \\
RoboTurk~\cite{DBLP:journals/corr/abs-1811-02790} & 0.70 & UTokyo PR2 Fridge~\cite{oh2023pr2utokyodatasets} & 0.01 \\
Berkeley Autolab UR5~\cite{BerkeleyUR5Website} & 0.35 & & \\
\bottomrule
\end{tabular}
\end{table}

\noindent\textbf{Teacher Pre-Training and Student Initialization.}
We pre-train two separate 4B teacher policies on this corpus: the ReOPD-OFT teacher policy using cross-entropy over action bins, and the ReOPD-Flow teacher policy using the conditional flow-matching objective described in \cref{sec:policy_model_flow_matching_continuous_actions}.
Only these two teacher policies undergo large-scale pre-training.
For each teacher, we construct a 1B student by retaining its vision encoder, embedding table, action input and output modules, and the first 9 of its 36 decoder layers (\cref{sec:policy_model_details}).
The student policy parameters are therefore a subset of the corresponding teacher's parameters and are initialized by direct copying, without separate student pre-training.
The teachers and initialized students subsequently undergo benchmark-specific SFT, as detailed in \cref{sec:training_details}.

\subsection{Real-World Data Collection}
\label{sec:real_world_data_collection}

\begin{figure}[t]
\centering
\includegraphics[width=\linewidth]{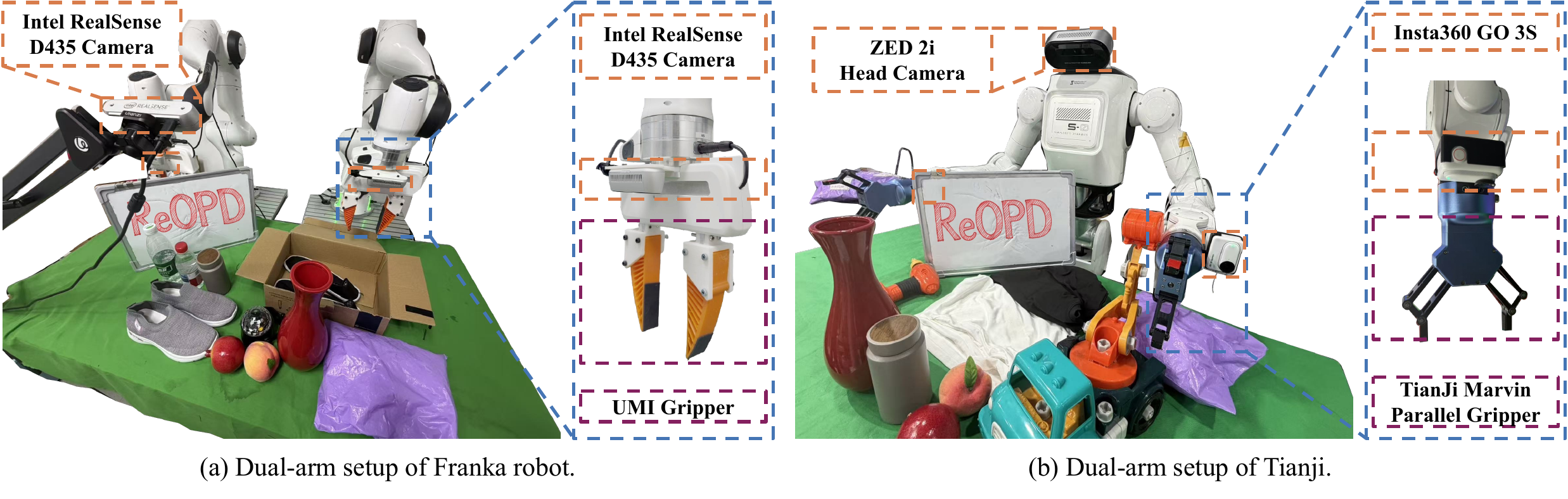}
\vspace{-0.7cm}
\caption{\textbf{Real-World Setups.} Dual-arm Franka (a) and Tianji (b) platforms with cameras and grippers.}
\label{fig:appd_realworld_setup}
\vspace{-0.3cm}
\end{figure}

The real-world experiments cover four manipulation tasks on two dual-arm platforms, Franka and Tianji (\cref{fig:appd_realworld_setup}), with two tasks on each platform.
On both platforms, the policy observes RGB images from one scene camera and two wrist cameras, each resized to $256\times256$ as described in \cref{sec:policy_model_details}.
For every task, the teacher and the SFT baselines are trained on all collected demonstrations, whereas the student SFT warm-up uses only a subset of them.
Human interventions during the online training of HIL-ReOPD are given through the same teleoperation interface that is used to collect the demonstrations.
An operator judges task success according to the criteria below.

\noindent\textbf{Franka Platform.}
The first setup is a dual-arm system with two Franka Research 3 arms and 3D-printed UMI grippers.
An Intel RealSense D435 camera provides the third-person view, and two RealSense D435 cameras are mounted on the wrists.
We collect 100 demonstrations per task with a 3D SpaceMouse, 30 of which are used for the student SFT warm-up.

\emph{(1) Place Shoes into Boxes.} The robot picks up both shoes of a pair and places them into the boxes. A trial succeeds only when both shoes are fully inside the boxes.

\emph{(2) Unscrew the Bottle Cap.} The robot stabilizes a bottle with one arm while the other arm unscrews and lifts the cap. A trial succeeds only when the cap is fully unscrewed and lifted clear of the bottle.

\noindent\textbf{Tianji Platform.}
The second setup is a dual-arm Tianji Marvin robot with two 7-DoF arms and parallel-jaw grippers.
A head-mounted ZED 2i camera provides an egocentric scene view, and two wrist-mounted Insta360 GO 3S cameras capture close-range interactions around the end effectors.
Demonstrations are collected with the PICO VR teleoperation platform, which provides end-effector commands together with gripper open and close commands, and every trajectory is synchronized with the three camera streams.
We collect 200 demonstrations for each task, 50 of which are used for the student SFT warm-up.

\emph{(3) Insert and Tighten Screw.} The robot aligns a screw with a hole in a toy car and uses a tool to screw it in. A trial succeeds only when the screw is screwed into the toy car and tightened in place.

\emph{(4) Fold the T-shirt.} The robot folds a T-shirt laid flat on the table through two prescribed folding motions. A trial succeeds only when both folds follow the prescribed trajectories and leave the T-shirt in a square shape.

\section{Training Details}
\label{sec:training_details}

On every benchmark, training consists of SFT warm-up followed by ReOPD post-training.
Simulation experiments run on a single server with 8 NVIDIA RTX PRO 5000 GPUs, and real-world experiments run on a single NVIDIA RTX 4090 GPU.
\cref{tab:appd_training_sim,tab:appd_training_real} list the settings of the two stages in simulation and in the real world.

\subsection{Simulation Benchmarks}
\label{sec:training_simulation}

\begin{table}[t]
\centering
\small
\renewcommand{\arraystretch}{1.1}
\setlength{\tabcolsep}{8pt}
\caption{\textbf{Training Details in Simulation.} Settings shared by ReOPD-OFT and ReOPD-Flow on LIBERO and RoboTwin 2.0.}
\vspace{-0.1cm}
\label{tab:appd_training_sim}
\begin{tabular}{lcc}
\toprule
\textbf{Setting} & \textbf{LIBERO} & \textbf{RoboTwin 2.0} \\
\midrule
\rowcolor{mygray}
\multicolumn{3}{c}{\textit{SFT Stage}} \\
Observation & \multicolumn{2}{c}{One third-person RGB image at $256\times256$ resolution} \\
Action chunk $(H,d_a)$ & $(8,7)$ & $(25,14)$ \\
1B student data & 1 trajectory per task & 1,000 trajectories per task \\
1B student epochs & 200 & 20 \\
4B teacher data & All demonstrations of each suite & 1,000 + 500 public trajectories per task \\
4B teacher epochs & 50 & 10 \\
Optimizer & \multicolumn{2}{c}{AdamW} \\
Learning rate & \multicolumn{2}{c}{$1\times10^{-5}$} \\
Global batch size & \multicolumn{2}{c}{64} \\
\midrule
\rowcolor{mygray}
\multicolumn{3}{c}{\textit{ReOPD Stage}} \\
Trajectories per iteration & \multicolumn{2}{c}{512} \\
Mini-batches per iteration & \multicolumn{2}{c}{4} \\
Maximum episode length & Spatial 240, Object/Goal 320, Long 576 & Task-specific (see text) \\
Policy learning rate & $2\times10^{-5}$ & $1\times10^{-5}$ \\
Value learning rate & $2\times10^{-4}$ & $1\times10^{-4}$ \\
Gradient clipping & \multicolumn{2}{c}{10} \\
GAE $(\gamma,\lambda)$ & \multicolumn{2}{c}{$(0.99,0.95)$} \\
Ratio clipping $(\epsilon_-,\epsilon_+)$ & \multicolumn{2}{c}{$(0.2,0.28)$} \\
Schedule $(\kappa,\phi)$ & \multicolumn{2}{c}{$(6,1/4)$} \\
Schedule horizon $N$ & Long 400, others 250 & Task-specific (see text) \\
ReOPD-OFT sampling temperature & \multicolumn{2}{c}{1.0} \\
ReOPD-Flow $(K,\eta,|\mathcal{K}_t|)$ & \multicolumn{2}{c}{$(5,0.5,2)$} \\
Evaluation interval & \multicolumn{2}{c}{5 iterations} \\
Evaluation trials per task & 50 & 128 \\
\bottomrule
\vspace{-0.5cm}
\end{tabular}
\end{table}

\noindent\textbf{SFT Stage.}
Following prior works~\cite{li2025simplevla,chen2026last}, the 1B student on LIBERO is fine-tuned on one trajectory per task, whereas the 4B teacher is fine-tuned on all demonstrations of each suite.
On RoboTwin 2.0, we collect 1,000 demonstration trajectories per task in simulation, and following SimpleVLA-RL~\cite{li2025simplevla}, the 1B student is fine-tuned on them, whereas the 4B teacher additionally uses the 500 publicly released demonstrations per task recorded under domain randomization~\cite{chen2025robotwin}.
SFT trains the ReOPD-OFT policies with cross-entropy over the 256 action bins and the ReOPD-Flow policies with the conditional flow-matching loss.
Both use Accelerate~\cite{accelerate} and DeepSpeed with the AdamW optimizer~\cite{loshchilov2017decoupled}.

\noindent\textbf{ReOPD Stage.}
We implement ReOPD using verl~\cite{sheng2025hybridflow} with Ray~\cite{moritz2018ray} and FSDP~\cite{zhao2023pytorch} with gradient and optimizer-state offloading, initialize the 1B student from its SFT checkpoint, and keep the 4B SFT model fixed as the teacher throughout training.
The trajectories of each iteration are evenly split into mini-batches for a single pass of updates.
On RoboTwin 2.0, we follow SimpleVLA-RL in using domain-randomized task configurations with seen instructions.
Episodes are capped at 400 environment steps for \texttt{handover\_block} and \texttt{stack\_bowls\_two}, 600 for \texttt{blocks\_ranking\_rgb}, 800 for \texttt{put\_bottles\_dustbin}, and 200 for the remaining eight tasks.

The schedule horizon $N$ in \cref{eq:appd_schedule} matches the training horizon shown in the learning curves.
On LIBERO, $N=250$ for Spatial, Object, and Goal, and $N=400$ for Long.
On RoboTwin 2.0 (\cref{fig:appd_robotwin_oft}), $N=300$ for \texttt{beat\_block\_hammer}, \texttt{move\_can\_pot}, \texttt{handover\_block}, \texttt{stack\_bowls\_two}, \texttt{blocks\_ranking\_rgb}, and \texttt{put\_bottles\_dustbin}; $N=200$ for the remaining six tasks.

\subsection{Real-World Experiments}
\label{sec:real_world_experiments}

\noindent\textbf{SFT Stage.}
For real-world experiments, the ReOPD-OFT student and teacher policies control two arms and are fine-tuned with cross-entropy over the 256 action bins using Accelerate~\cite{accelerate} with AdamW~\cite{loshchilov2017decoupled}.
The 4B teacher is fine-tuned on all demonstrations of each task, whereas the 1B student is warmed up on a subset of them with the same observation format and optimization settings.

\noindent\textbf{HIL-ReOPD Stage.}
The 1B student policy is then trained with HIL-ReOPD, while the 4B SFT teacher policy stays fixed.
Each iteration collects 10 trajectories, which may be fully autonomous or include human interventions, and performs a single pass of updates over these trajectories.
Human corrections use the same teleoperation interface as demonstration collection.
The operator labels task success at the end of each episode, and the autonomous actions and human corrections in each trajectory are used together to update the policy.
The index $n$ in \cref{eq:appd_schedule} counts these training iterations, with schedule horizon $N=10$ for Franka and $N=20$ for Tianji, corresponding to online training budgets of 100 and 200 trajectories per task, respectively.
Human chunks receive no teacher credit and bypass the fusion, and each of them is assigned the maximum environmental advantage in its rollout batch.

\noindent\textbf{Evaluation.}
During training, we evaluate every 2 iterations on Franka and every 4 iterations on Tianji, using 10 trials per task at each evaluation.
Final evaluation uses 30 trials per task and setting, covering the original scene and object, background, and lighting variations.

\begin{table}[t]
\centering
\small
\renewcommand{\arraystretch}{1.1}
\setlength{\tabcolsep}{8pt}
\caption{\textbf{Training Details in Real-World Experiments.} Settings of HIL-ReOPD and its 4B SFT teacher on Franka and Tianji.}
\label{tab:appd_training_real}
\begin{tabular}{lcc}
\toprule
\textbf{Setting} & \textbf{Franka} & \textbf{Tianji} \\
\midrule
\rowcolor{mygray}
\multicolumn{3}{c}{\textit{SFT Stage}} \\
Observation & \multicolumn{2}{c}{1 scene + 2 wrist RGB views, $256\times256$ each} \\
Action chunk $(H,d_a)$ & $(8,14)$ & $(16,14)$ \\
4B teacher data & 100 demonstrations per task & 200 demonstrations per task \\
1B student data & 30 demonstrations per task & 50 demonstrations per task \\
Epochs & \multicolumn{2}{c}{200} \\
Optimizer & \multicolumn{2}{c}{AdamW} \\
Learning rate & \multicolumn{2}{c}{$5\times10^{-5}$} \\
Global batch size & \multicolumn{2}{c}{64} \\
\midrule
\rowcolor{mygray}
\multicolumn{3}{c}{\textit{HIL-ReOPD Stage}} \\
Intervention device & SpaceMouse & PICO VR \\
Online trajectories per task & 100 & 200 \\
Trajectories per iteration & \multicolumn{2}{c}{10} \\
Policy learning rate & \multicolumn{2}{c}{$1\times10^{-6}$} \\
Value learning rate & \multicolumn{2}{c}{$1\times10^{-4}$} \\
GAE $(\gamma,\lambda)$ & \multicolumn{2}{c}{$(0.99,0.95)$} \\
Ratio clipping $(\epsilon_-,\epsilon_+)$ & \multicolumn{2}{c}{$(0.2,0.28)$} \\
Schedule $(\kappa,\phi)$ & \multicolumn{2}{c}{$(6,1/4)$} \\
Schedule horizon $N$ & 10 & 20 \\
Sampling temperature & \multicolumn{2}{c}{1.0} \\
Training evaluation interval & 2 iterations & 4 iterations \\
Training evaluation trials per task & \multicolumn{2}{c}{10} \\
Final evaluation trials per task and setting & \multicolumn{2}{c}{30} \\
\bottomrule
\end{tabular}
\end{table}

\section{Additional Quantitative Analysis}
\label{sec:additional_quantitative_analysis}

\subsection{Learning Curves of ReOPD-OFT and ReOPD-Flow on RoboTwin 2.0}
\label{sec:learning_curves_of_reopd_oft_and_reopd_flow_on_robotwin_2_0}

\begin{figure}[H]
  \centering
  \includegraphics[width=\linewidth]{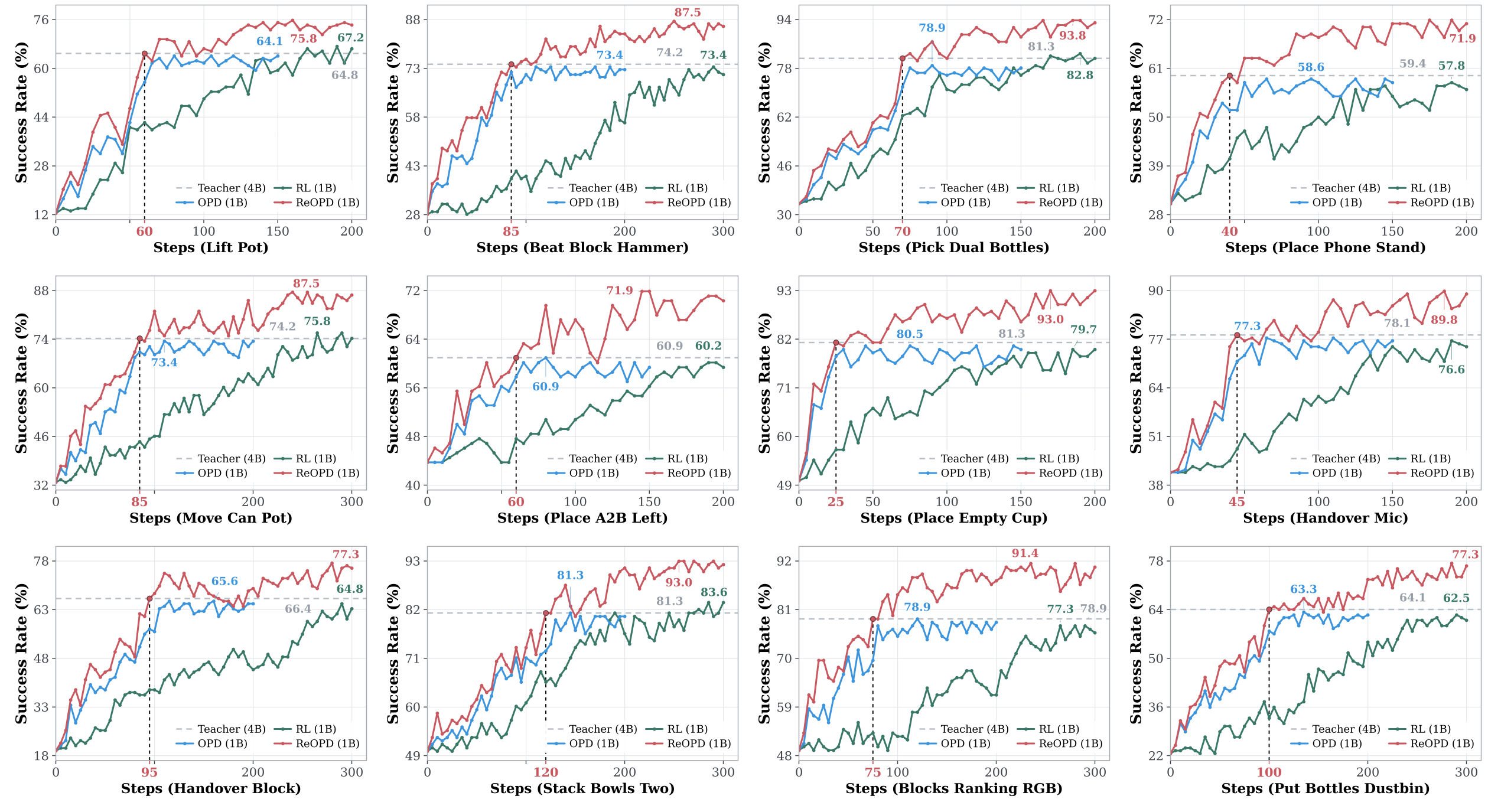}
  \vspace{-0.8cm}
  \caption{\textbf{Learning Curves of ReOPD-OFT on RoboTwin 2.0.} Single-run success rates for ReOPD-OFT and RL/OPD baselines with the same 1B policy architecture. Horizontal dashed lines and gray numbers show the 4B SFT teacher policy's success rate, colored numbers give the highest success rate of each student policy, and vertical dashed lines mark the first step at which the ReOPD-OFT policy matches the teacher policy.}
  \label{fig:appd_robotwin_oft}
\end{figure}

\begin{figure}[H]
  \centering
  \vspace{-0.5cm}
  \includegraphics[width=\linewidth]{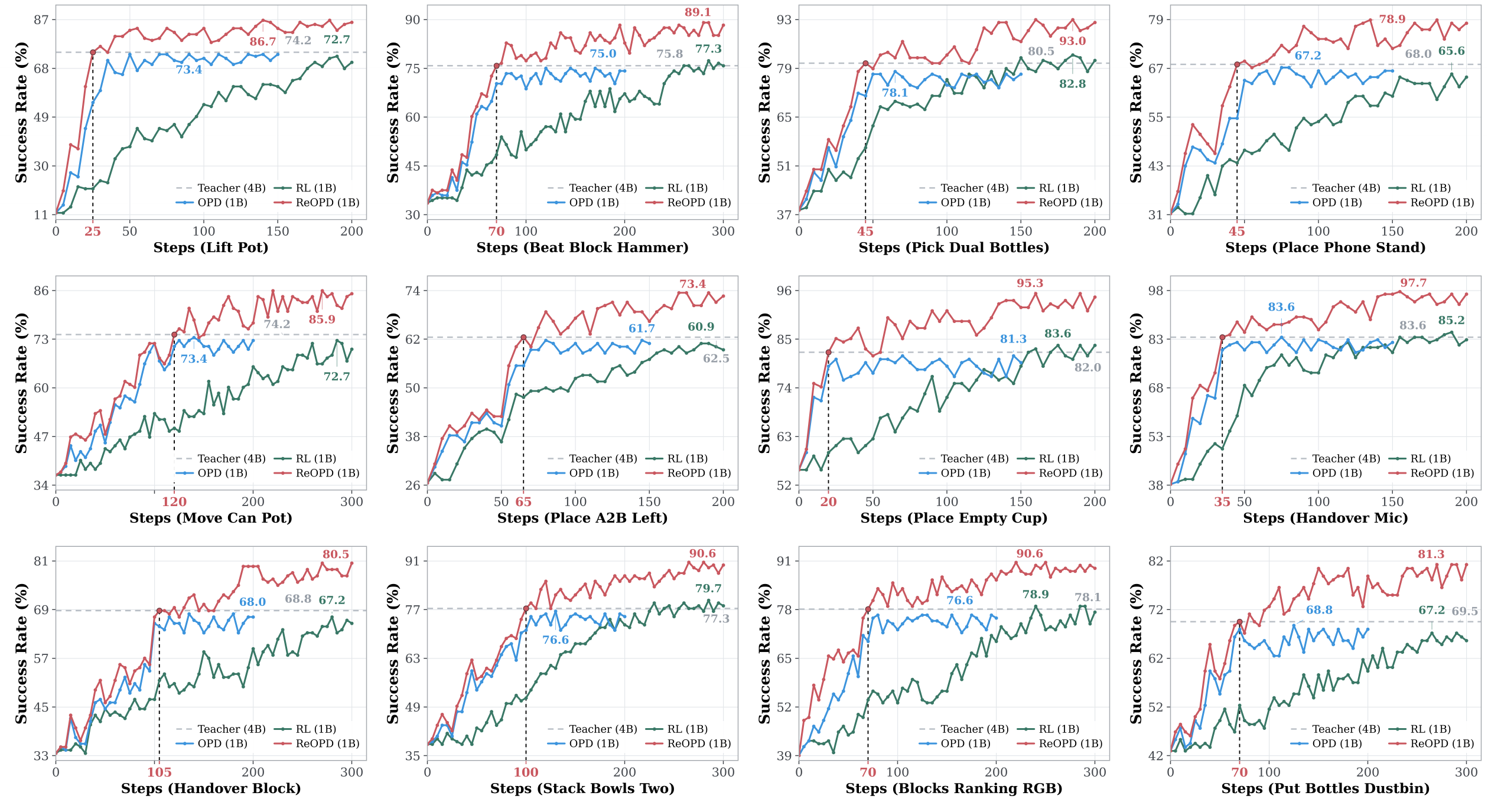}
  \vspace{-0.8cm}
  \caption{\textbf{Learning Curves of ReOPD-Flow on RoboTwin 2.0.} Single-run success rates for ReOPD-Flow and RL/OPD baselines with the same 1B policy architecture. Horizontal dashed lines and gray numbers show the 4B SFT teacher policy's success rate, colored numbers give the highest success rate of each student policy, and vertical dashed lines mark the first step at which the ReOPD-Flow policy matches the teacher policy.}
  \label{fig:appd_robotwin_flow}
  \vspace{-0.8cm}
\end{figure}

\cref{fig:appd_robotwin_oft,fig:appd_robotwin_flow} compare ReOPD-OFT and ReOPD-Flow with RL-only and OPD-only training on the 12 RoboTwin 2.0 tasks, using the same 1B policy architecture within each comparison and the corresponding 4B SFT teacher policy as a reference.
RL-only training improves gradually under sparse rewards, while OPD-only training makes rapid initial progress but plateaus near the teacher policy's performance.
OPD-only training is stopped after the success rate plateaus for an extended period, indicating convergence; its curves therefore end earlier.
Both ReOPD-OFT and ReOPD-Flow combine fast early learning with continued improvement later in training.
Their student policies reach the corresponding teacher policy's success rate within 25--120 and 20--120 training steps, respectively, and their highest observed success rates exceed the teacher policy's by more than 10 percentage points on every task.
These trends support the stage-adaptive design: teacher guidance helps the student learn effective behaviors early, while increasing the priority of environmental feedback supports further improvement beyond the teacher.

\begin{figure}[H]
  \centering
  \includegraphics[width=0.8\linewidth]{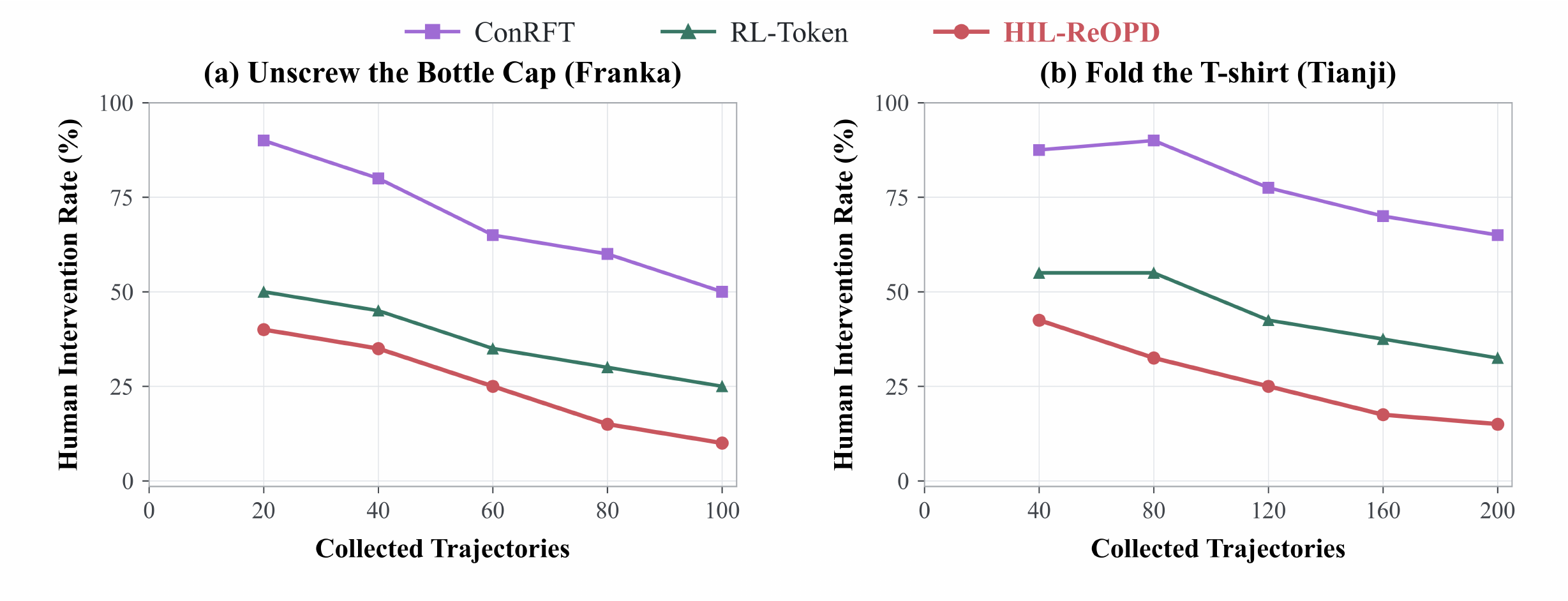}
  \vspace{-0.5cm}
  \caption{\textbf{Human Intervention During Real-World Training.} Fraction of trajectories containing at least one human correction in consecutive windows of (a)~20 trajectories on Franka and (b)~40 on Tianji. The horizontal axis marks the total number of trajectories collected at the end of each window.}
  \label{fig:appd_hil_intervention}
\end{figure}

\subsection{Human Intervention Analysis in Real-World Experiments}
\label{sec:human_intervention_analysis_in_real_world_experiments}

\cref{fig:appd_hil_intervention} compares human interventions during training with HIL-ReOPD, ConRFT, and RL-Token on Unscrew the Bottle Cap (Franka) and Fold the T-shirt (Tianji).
All methods use the same online trajectory budget on each task: 100 for Franka and 200 for Tianji.
We divide the collected trajectories into consecutive, non-overlapping windows of 20 on Franka and 40 on Tianji.
The intervention rate is the fraction of trajectories within each window that contain at least one human correction; each trajectory is counted once, regardless of the number of corrections.
The horizontal axis indicates the total number of trajectories collected at the end of the window.
HIL-ReOPD has the lowest intervention rate in every window on both tasks, decreasing to 10\% on Franka and 15\% on Tianji in the final window.
Despite receiving interventions in a larger fraction of their training trajectories, both baselines achieve lower final success rates (Table~\ref{tab:real_world_generalization} of the main paper).
On Unscrew the Bottle Cap, HIL-ReOPD achieves 93.3\% success, compared with 80.0\% for RL-Token and 70.0\% for ConRFT; on Fold the T-shirt, the corresponding rates are 63.3\%, 56.7\%, and 10.0\%.
These results show that HIL-ReOPD combines higher task success with less frequent human intervention, rather than relying on corrections in more training trajectories.

\subsection{Sensitivity to Schedule Hyperparameters}
\label{sec:hyperparameters_of_stage_adaptive_reinforced_consensus}

\begin{figure}[t]
  \centering
  \includegraphics[width=0.95\linewidth]{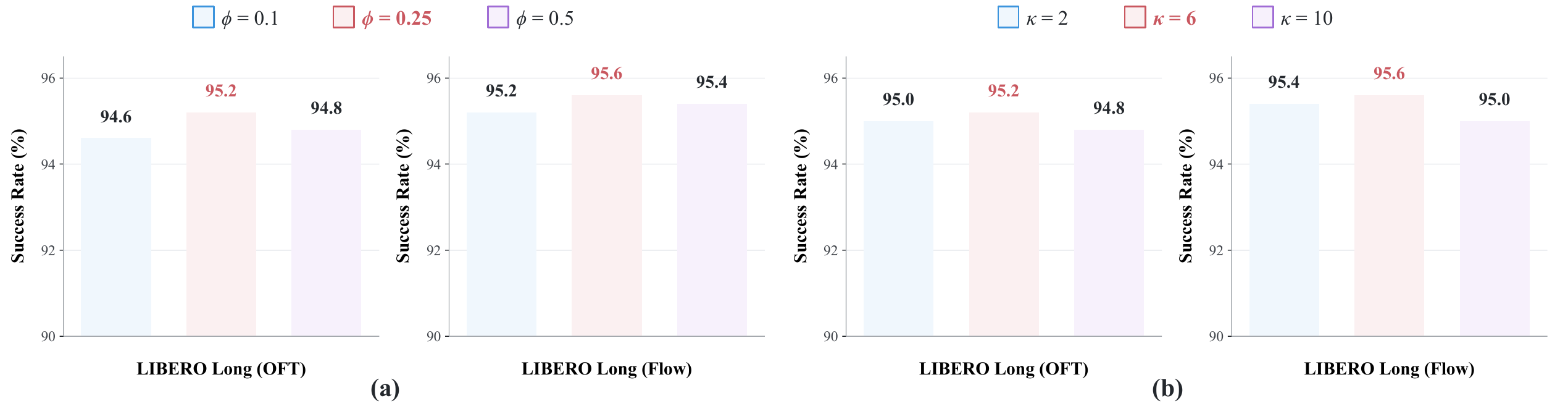}
  \vspace{-0.4cm}
  \caption{\textbf{Ablation of the Stage-Adaptive Schedule.} Success rates on LIBERO-Long for ReOPD-OFT and ReOPD-Flow when varying (a)~the handover point $\phi$ at fixed $\kappa=6$ and (b)~the transition sharpness $\kappa$ at fixed $\phi=1/4$. Red marks the default setting $(\phi,\kappa)=(1/4,6)$.}
  \label{fig:appd_ablation_1}
\end{figure}

We evaluate sensitivity to the handover point $\phi\in\{0.1,0.25,0.5\}$ and transition sharpness $\kappa\in\{2,6,10\}$ on LIBERO-Long.
The former determines when priority passes from the teacher to the environment, and the latter controls how sharply the weights change (\cref{eq:appd_schedule}).
We vary one parameter at a time, holding the other at its default in $(\phi,\kappa)=(1/4,6)$.
Across the tested settings, success rates span only 94.6--95.2\% for ReOPD-OFT and 95.0--95.6\% for ReOPD-Flow (\cref{fig:appd_ablation_1}).
The maximum variation is thus 0.6 percentage points for either method, indicating low sensitivity to both hyperparameters within these ranges.
We retain the default setting, which achieves the highest success rate for both methods.

\subsection{Success-Triggered Leadership Handover}
\label{sec:task_success_rate_for_reinforced_consensus}

\begin{figure}[t]
  \centering
  \includegraphics[width=0.95\linewidth]{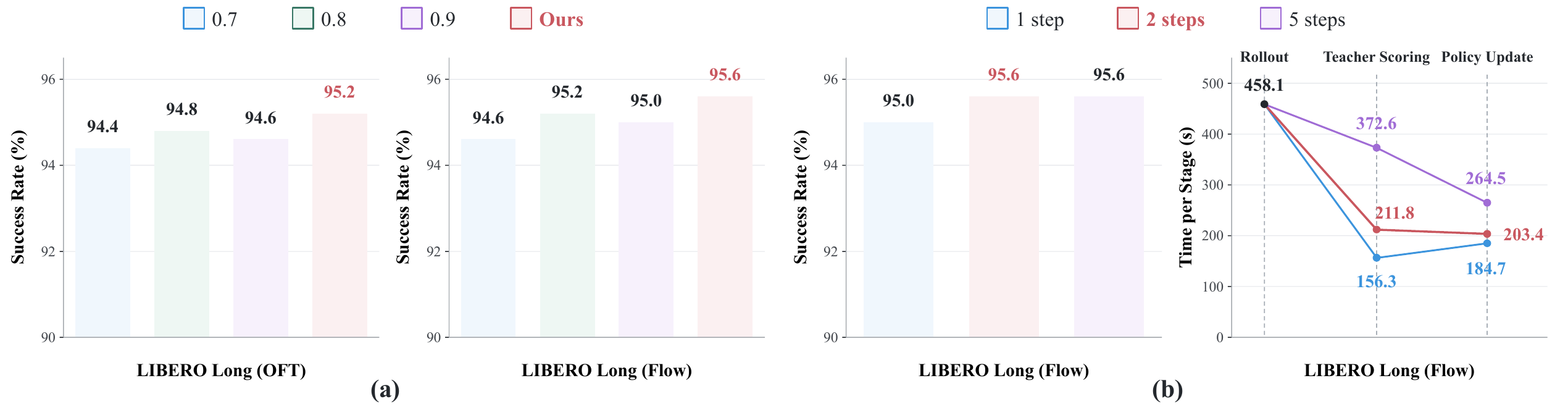}
  \vspace{-0.4cm}
  \caption{\textbf{Ablations of Leadership Handover and Transition Selection on LIBERO-Long.} (a)~Success-triggered handover at thresholds of 70\%, 80\%, and 90\% versus the default stage-adaptive schedule (Ours). (b)~ReOPD-Flow success rates and per-iteration training time for rollout, teacher scoring, and policy updates with $|\mathcal{K}_t|\in\{1,2,5\}$ selected transitions out of $K=5$ steps. Red marks the defaults.}
  \label{fig:appd_ablation_2}
  \vspace{-0.4cm}
\end{figure}

We examine an alternative design in which environmental feedback takes priority once the estimated task success rate reaches a threshold.
On LIBERO-Long, we compare thresholds of 70\%, 80\%, and 90\% with ReOPD's default schedule based on training progress (\cref{fig:appd_ablation_2}(a)).
Success-triggered handover performs well across the tested thresholds, with 80\% yielding the best results: 94.8\% for ReOPD-OFT and 95.2\% for ReOPD-Flow.
The default schedule achieves 95.2\% and 95.6\%, respectively, improving both by 0.4 percentage points.
Task success therefore provides a viable signal for leadership handover, although the default schedule achieves slightly better performance without requiring an additional success-rate threshold.

\subsection{Number of Selected Denoising Transitions}
\label{sec:transition_selection_count_in_reopd_flow_training}

We compare selecting $|\mathcal{K}_t|\in\{1,2,5\}$ stochastic transitions per decision for ReOPD-Flow on LIBERO-Long, keeping $K=5$ denoising steps and using deterministic denoising at evaluation.
Selecting more transitions provides additional samples for teacher scoring and policy updates, increasing training cost.
As shown in \cref{fig:appd_ablation_2}(b), selecting 1, 2, and 5 transitions yields success rates of 95.0\%, 95.6\%, and 95.6\%, with total per-iteration times of 799.1\,s, 873.3\,s, and 1,095.2\,s for rollout, teacher scoring, and policy updates.
Moving from one to two transitions improves success by 0.6 percentage points with a 9.3\% increase in training time.
Compared with all five transitions, selecting two achieves the same success rate while reducing training time by 20.3\%.
Selecting two transitions therefore offers the best balance between task performance and training time among the tested settings, supporting our default choice of $|\mathcal{K}_t|=2$.

\section{Additional Qualitative Analysis}
\label{sec:additional_qualitative_analysis}

\begin{figure}[htbp]
  \centering
  \includegraphics[width=\linewidth,height=0.9\textheight,keepaspectratio]{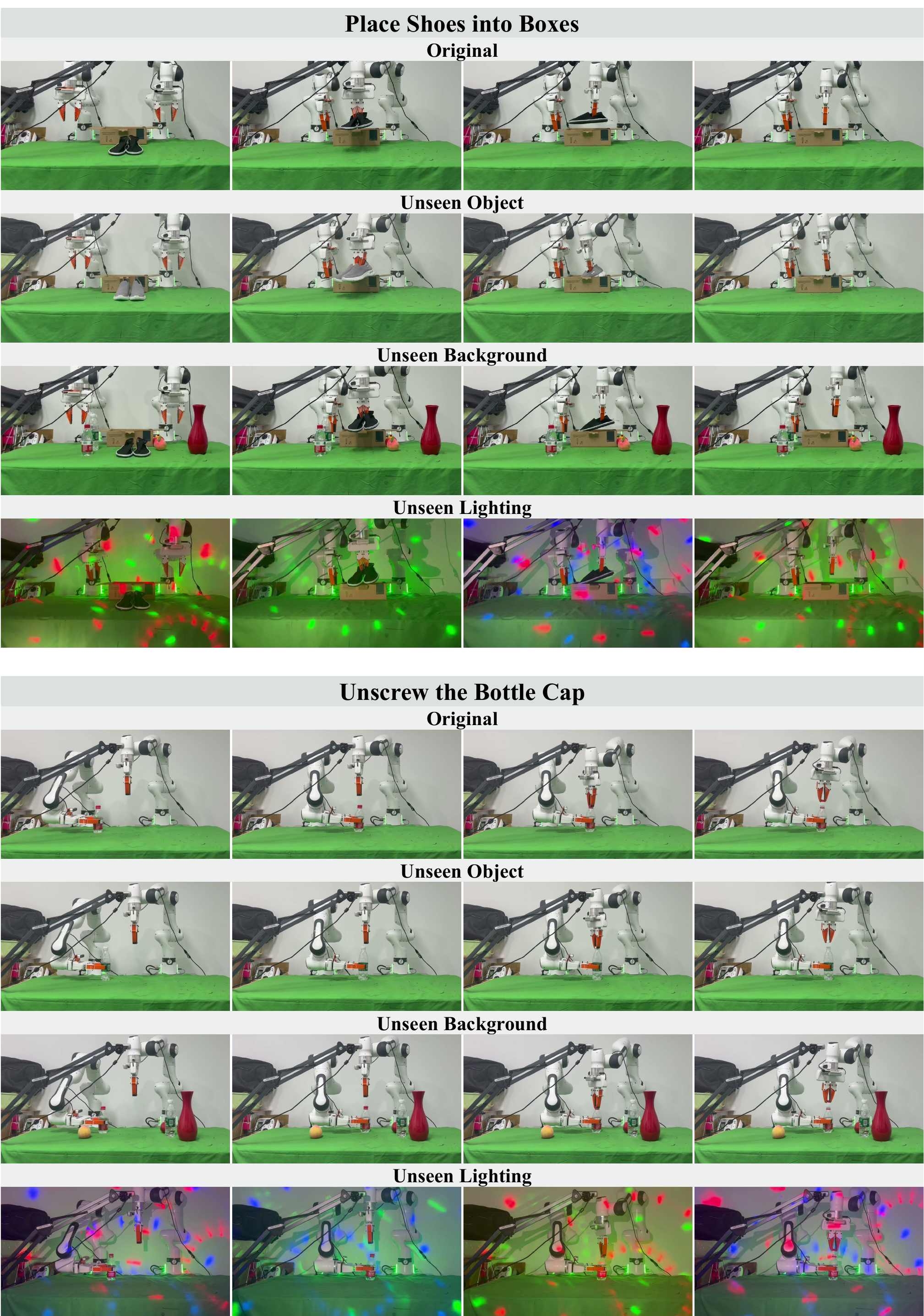}
  \caption{\textbf{HIL-ReOPD Rollouts on Franka.} Successful executions of Place Shoes into Boxes and Unscrew the Bottle Cap in the original scene and with unseen objects, backgrounds, and lighting. Each row shows a sequence progressing from left to right.}
  \label{fig:appd_real_world_franka}
\end{figure}

\begin{figure}[htbp]
  \centering
  \includegraphics[width=\linewidth,height=0.9\textheight,keepaspectratio]{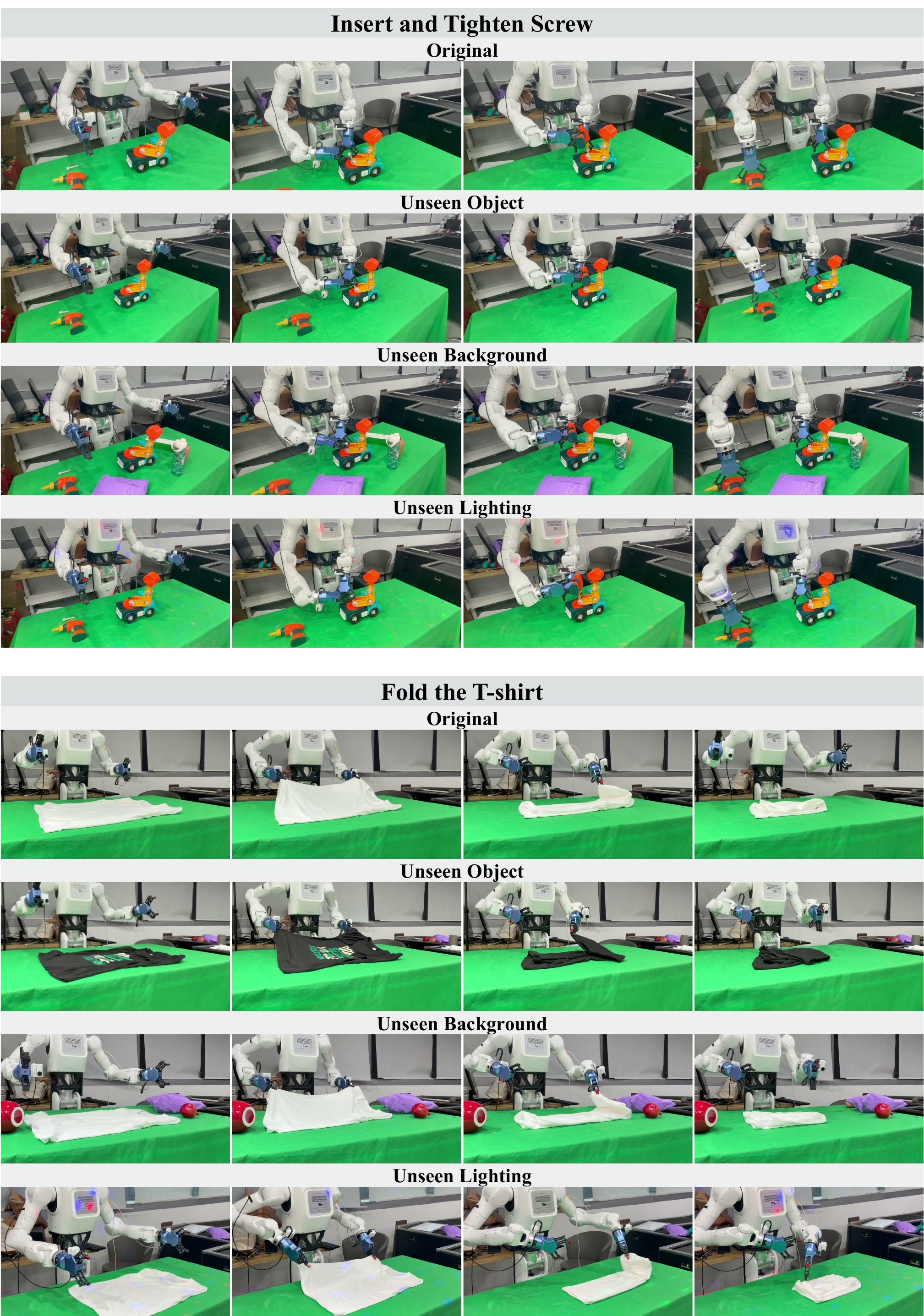}
  \caption{\textbf{HIL-ReOPD Rollouts on Tianji.} Successful executions of Insert and Tighten Screw and Fold the T-shirt in the original scene and with unseen objects, backgrounds, and lighting. Each row shows a sequence progressing from left to right.}
  \label{fig:appd_real_world_tianji}
\end{figure}

\cref{fig:appd_real_world_franka,fig:appd_real_world_tianji} present successful HIL-ReOPD rollouts on Franka and Tianji, respectively, covering all four real-world tasks.
Each task is shown in the original scene and under the object, background, and lighting variations evaluated in Sec.~\ref{sec:real_world} of the main paper.
On Franka (\cref{fig:appd_real_world_franka}), the policy lifts and places the shoes into the box, and stabilizes the bottle with one gripper while the other unscrews and removes the cap.
The generalization examples show successful execution with unseen objects, including a different pair of shoes, as well as background clutter and colored illumination.
On Tianji (\cref{fig:appd_real_world_tianji}), the policy inserts a screw into the toy vehicle and uses a screwdriver to tighten it, and performs two successive folds to form a compact folded shirt.
These behaviors are also illustrated under the tested visual variations, including folding an unseen dark printed shirt.
Together, the sequences complement the quantitative results by showing coordinated execution across successive manipulation stages under changes in objects and scene appearance.

\section{Failure Case Analysis}
\label{sec:failure_case_analysis}

\begin{figure}[htbp]
  \centering
  \includegraphics[width=\linewidth]{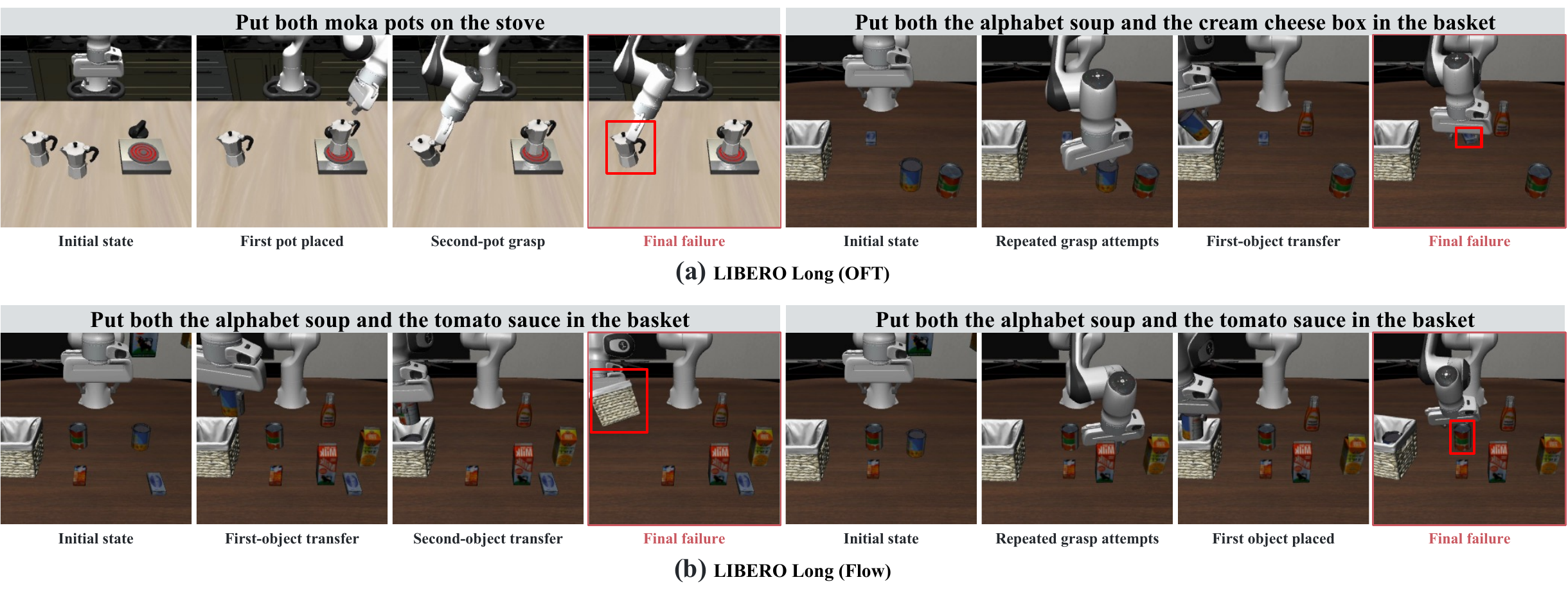}
  \caption{\textbf{Failure Cases on LIBERO-Long.} (a)~The ReOPD-OFT policy leaves the second moka pot off the stove and fails to pick up the cream cheese box after placing the alphabet soup. (b)~The ReOPD-Flow policy lifts the basket during placement in one case and leaves the tomato sauce on the table in the other. Red boxes highlight the failures in the final frames.}
  \label{fig:appd_failure_libero}
\end{figure}

\noindent\textbf{LIBERO.}
\cref{fig:appd_failure_libero} shows four failure cases on LIBERO-Long, two for each instantiation.
In \cref{fig:appd_failure_libero}(a), the ReOPD-OFT policy places the first moka pot on the stove, but after grasping the second pot it makes little further progress and leaves the pot off the stove.
On the other task, it transfers the alphabet soup into the basket after repeated grasp attempts but then fails to pick up the cream cheese box.
In \cref{fig:appd_failure_libero}(b), the ReOPD-Flow policy carries the two cans toward the basket but lifts the basket during placement and withdrawal, displacing the receptacle that the task relies on.
In the second case, it places the alphabet soup in the basket after repeated grasp attempts but fails to transfer the tomato sauce before the interaction budget runs out.
In all four cases, the failure occurs after part of the task has been completed, reflecting two difficulties of long-horizon manipulation, namely recovering from an unsuccessful intermediate grasp and controlling contact with the receptacle.

\begin{figure}[htbp]
  \centering
  \includegraphics[width=\linewidth]{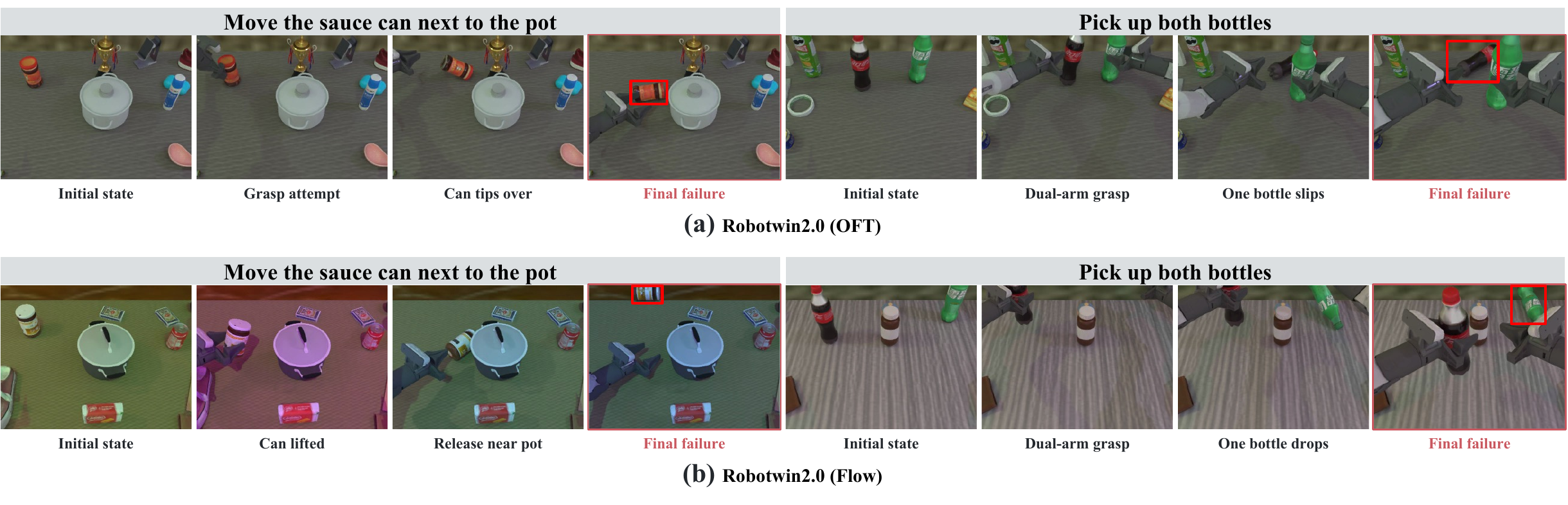}
  \caption{\textbf{Failure Cases on RoboTwin 2.0.} (a)~The ReOPD-OFT policy tips the sauce can over on Move Can Pot and lets one bottle slip on Pick Dual Bottles. (b)~The ReOPD-Flow policy releases the can on its side near the pot, where it rolls away, and lets the second bottle tip over before grasping it on Pick Dual Bottles. Red boxes highlight the failures in the final frames.}
  \label{fig:appd_failure_robotwin}
\end{figure}

\noindent\textbf{RoboTwin 2.0.}
\cref{fig:appd_failure_robotwin} shows failure cases on Move Can Pot and Pick Dual Bottles for both instantiations.
On Move Can Pot, the ReOPD-OFT policy tips the sauce can over while grasping it, leaving it lying on its side instead of standing next to the pot, whereas the ReOPD-Flow policy lifts the can but releases it on its side near the pot, after which it rolls away toward the edge of the table.
On Pick Dual Bottles, one bottle slips out of the gripper controlled by the ReOPD-OFT policy and falls over, and the ReOPD-Flow policy holds the cola bottle while the other bottle tips over before the second gripper secures it.
These failures arise in contact-rich stages, where small errors in grasp pose or release timing let the object tip, slip, or roll, especially when both arms must hold their objects at once.

\begin{figure}[htbp]
  \centering
  \includegraphics[width=\linewidth]{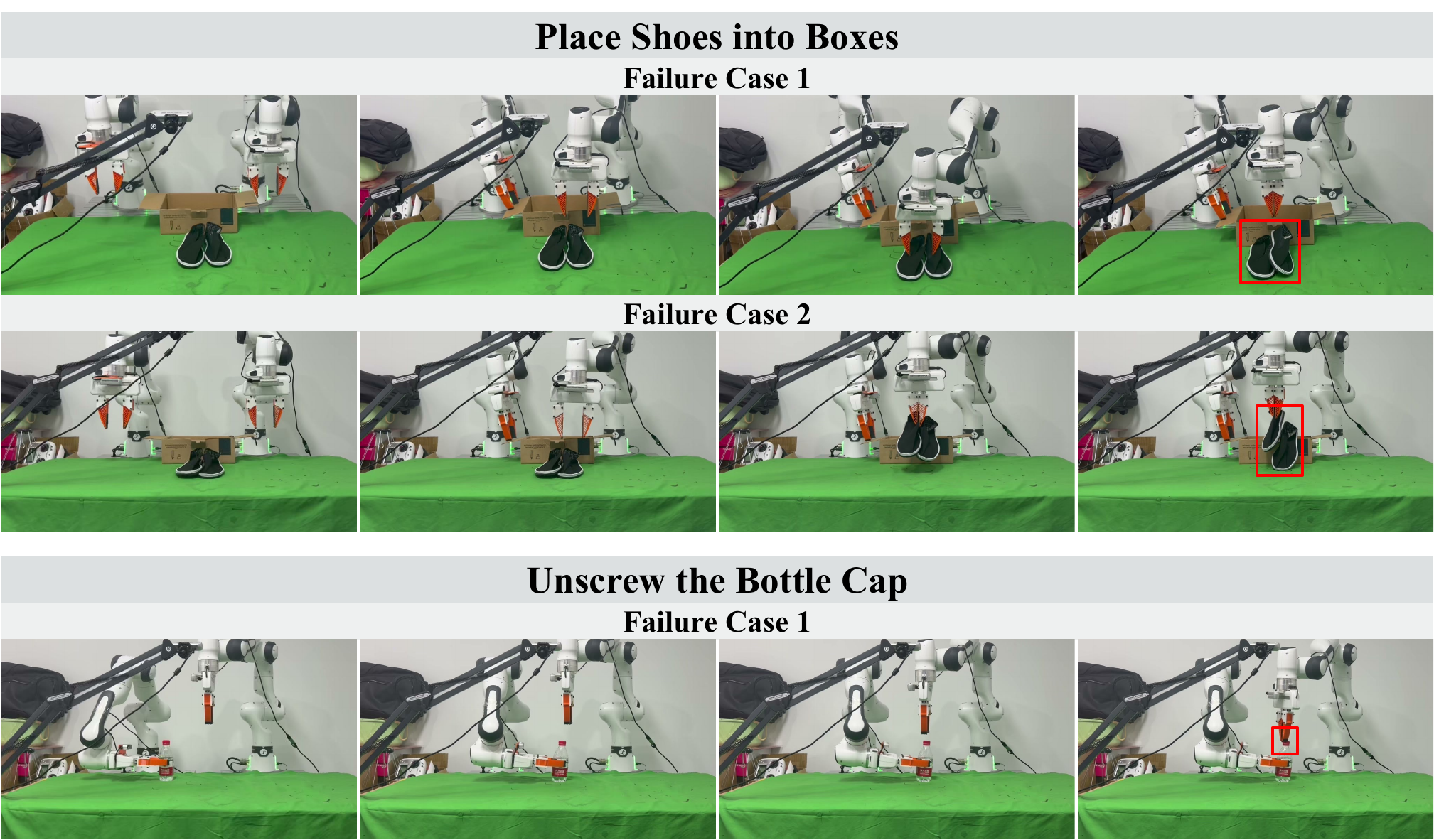}
  \caption{\textbf{HIL-ReOPD Failure Cases on Franka.} The shoes slip after lifting or hang unstably outside the box, and the bottle cap remains attached after the removal attempt. Each row progresses from left to right; red boxes highlight the unsuccessful outcomes.}
  \label{fig:appd_failure_real_franka}
\end{figure}

\begin{figure}[htbp]
  \centering
  \includegraphics[width=\linewidth]{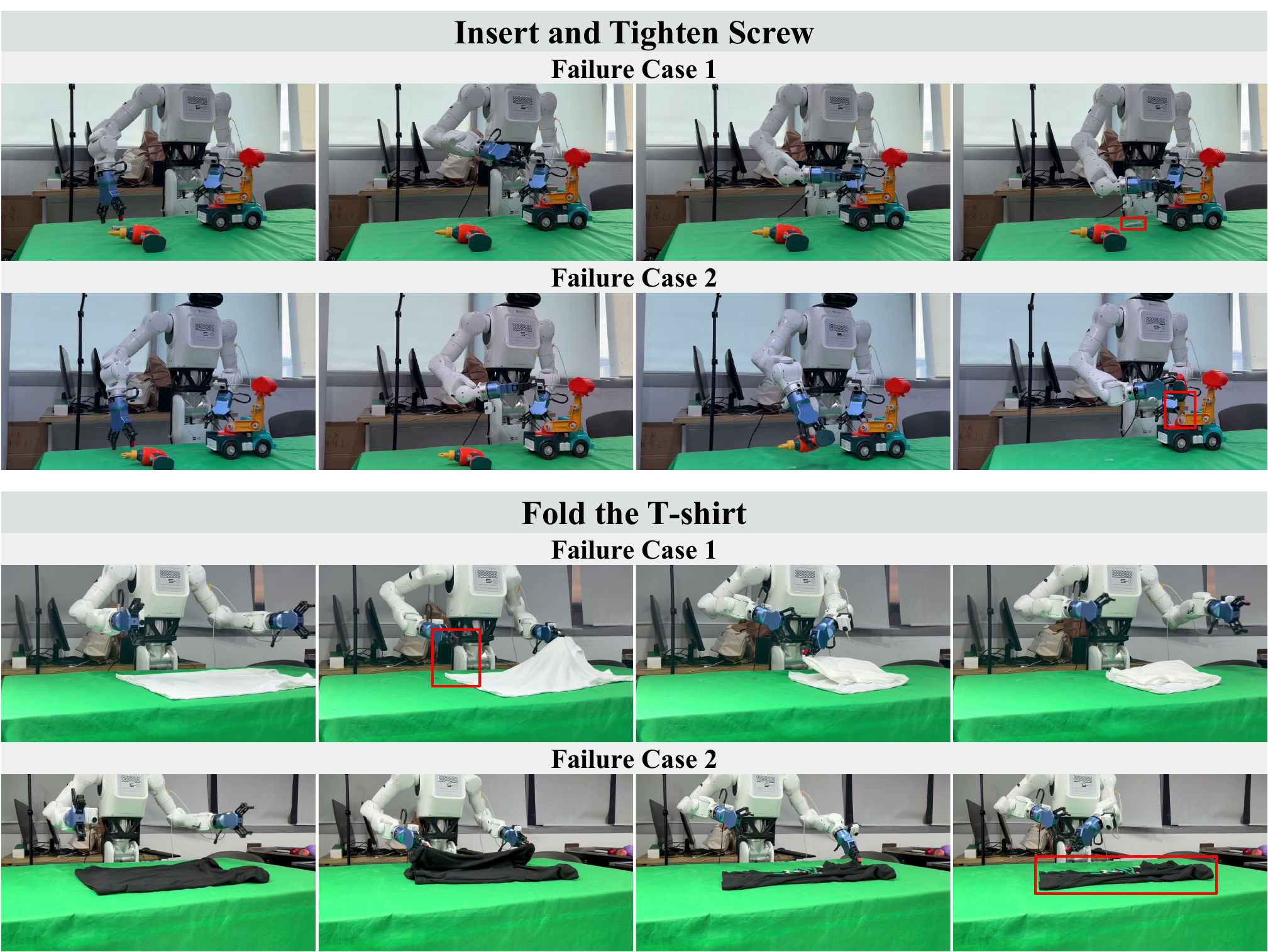}
  \caption{\textbf{HIL-ReOPD Failure Cases on Tianji.} Failed screw insertion or tightening and missed cloth grasps during the first or second fold. Each row progresses from left to right; red boxes mark failed interactions or incomplete task outcomes.}
  \label{fig:appd_failure_real_tianji}
\end{figure}

\noindent\textbf{Real-World.}
\cref{fig:appd_failure_real_franka,fig:appd_failure_real_tianji} present three failure cases on Franka and four on Tianji, respectively.
The Franka cases (\cref{fig:appd_failure_real_franka}) involve unstable shoe grasps and incomplete cap removal.
On Place Shoes into Boxes, the shoes slip back onto the table after being lifted in Case~1; in Case~2, they shift and rotate relative to each other, hanging unevenly in a nearly vertical orientation outside the box.
On Unscrew the Bottle Cap, one gripper stabilizes the bottle while the other contacts the cap, but the cap remains attached at the end of the attempt.

The Tianji cases (\cref{fig:appd_failure_real_tianji}) involve screw placement, tool alignment, and cloth grasping.
On Insert and Tighten Screw, the screw fails to remain in the target hole and falls onto the table before tightening begins in Case~1.
In Case~2, the robot picks up the screwdriver after attempting insertion, but repeated adjustments near the target do not establish effective tool contact for tightening.
On Fold the T-shirt, one gripper fails to secure its corner during the first fold in Case~1, causing the cloth to lift unevenly and leaving misaligned edges after the subsequent fold.
In Case~2, the gripper misses the cloth during the second fold, leaving the shirt in an elongated, half-folded state.
These examples highlight remaining difficulties in maintaining stable grasps, aligning tools with their targets, and regrasping deformable objects across successive manipulation stages.

\section{Further Discussion}
\label{sec:further_discussion}

Our evaluation covers two action parameterizations but uses a shared Qwen3-VL-based backbone and a 4B-to-1B teacher--student configuration.
The effectiveness of ReOPD across other backbone families and model-size combinations remains to be evaluated.
Real-world validation of HIL-ReOPD currently covers four manipulation tasks on two robotic platforms; its applicability to other embodiments, such as robots equipped with dexterous hands and humanoid robots, remains to be explored. Evaluating a wider range of teacher and student sizes could clarify how model capacity affects the balance between learning efficiency, task performance, and inference cost.
Extending ReOPD and HIL-ReOPD to dexterous manipulation and humanoid whole-body control would test whether teacher guidance and human corrections can support learning with more complex contact patterns and coordination requirements.
Another direction is to identify when human corrections contribute most to learning and develop selective intervention strategies that reduce operator effort while preserving their benefits.

\let\addtocontents\supplementaryaddtocontents

\end{document}